\documentclass[letterpaper]{article}
\usepackage[preprint]{aaai2027}
\usepackage[hyphens]{url}
\usepackage{graphicx}
\usepackage{natbib}
\usepackage{caption}
\usepackage{amsmath}
\usepackage{amssymb}
\usepackage{booktabs}
\usepackage{arydshln}
\usepackage{multirow}
\usepackage{algorithmic}
\DeclareCaptionStyle{ruled}{labelfont=normalfont,labelsep=colon,strut=off}
\newcommand{\method}{Register-Guided Context Scoring}
\newcommand{\supp}{the appendix}

\title{Register Tokens as Content-Independent References for Visual Token Compression in Multimodal LLMs}
\author{
    Nihao Niu\textsuperscript{\rm 2},
    Jingyuan Zhang\textsuperscript{\rm 2},
    Muyun Wu\textsuperscript{\rm 3},
    ZhiYe Yong\textsuperscript{\rm 4},
    Ke Xu\textsuperscript{\rm 1,2}\corresponding
}
\affiliations{
    \textsuperscript{\rm 1}State Key Laboratory of Opto-Electronic Information Acquisition and Protection Technology, Anhui University, Hefei, China\\
    \textsuperscript{\rm 2}School of Artificial Intelligence, Anhui University, Hefei, China\\
    \textsuperscript{\rm 3}University of Electronic Science and Technology of China, Chengdu, China\\
    \textsuperscript{\rm 4}Central South University, Changsha, China\\
    nhniu@stu.ahu.edu.cn, W124302047@stu.ahu.edu.cn, muyun.wu.cs@gmail.com, 8203230314@csu.edu.cn, xuke@ahu.edu.cn
}

\begin{document}

\maketitle

\begin{abstract}
Multimodal large language models encode images into hundreds to thousands of visual tokens, and inference cost forces aggressive compression. Importance scorers, heuristic or learnable, rely on statistics among the visual tokens themselves, so a token is kept when it resembles the majority. We term this limitation \textit{scoring-stage context blindness} and propose \method{}, which evaluates every token against an external reference frame. A small set of \textit{content-independent} register tokens joins the scorer's attention, and each token reads its relevance against every register. Per-token adaptive gating turns the signals into a bounded multiplicative modulation that refines the base ranking. In a controlled anchor study, content-derived summaries such as average or attention pooling duplicate what the scorer already aggregates and, at tight budgets, do not exceed a control that keeps the gating but receives no anchor signal. Over three training seeds, the gating carries the tight-budget gain; what the registers contribute is independence from image content rather than learned content, and their embeddings remain close to their random initialization. On Qwen2.5-VL-7B our scorer reaches 81.4\% average retention at a 5\% budget and 90.6\% at 10\% with up to 2.23 times prefill speedup, surpassing all compared training-free and learnable methods. The gains concentrate under such aggressive compression; at a 20\% budget our scorer is on par with the strongest alternative. Score concentration yields a zero-cost adaptive budget, and the gains transfer across architectures to LLaVA-OneVision-1.5-8B, with an extension to video understanding on MVBench.
\end{abstract}

\section{Introduction}

Multimodal Large Language Models such as Qwen2.5-VL~\cite{bai2025qwen25vl} and LLaVA-OneVision-1.5~\cite{an2025llavaonevision15} encode high-resolution images as dense visual token sequences~\cite{dosovitskiy2021vit}. Because attention scales quadratically with sequence length, this representation creates severe memory and latency bottlenecks: a single image in Qwen2.5-VL produces up to 16{,}384 visual tokens, and multi-image or video inputs push the count into the tens of thousands. Visual tokens are highly redundant~\cite{chen2024fastv,yang2025visionzip}, and in the most aggressive regime keeping only 5 to 10\% of them yields more than twofold prefill speedup, shifting the challenge from \textit{whether} to compress to \textit{what} to keep.

\begin{figure}[t]
\centering
\includegraphics[width=\columnwidth]{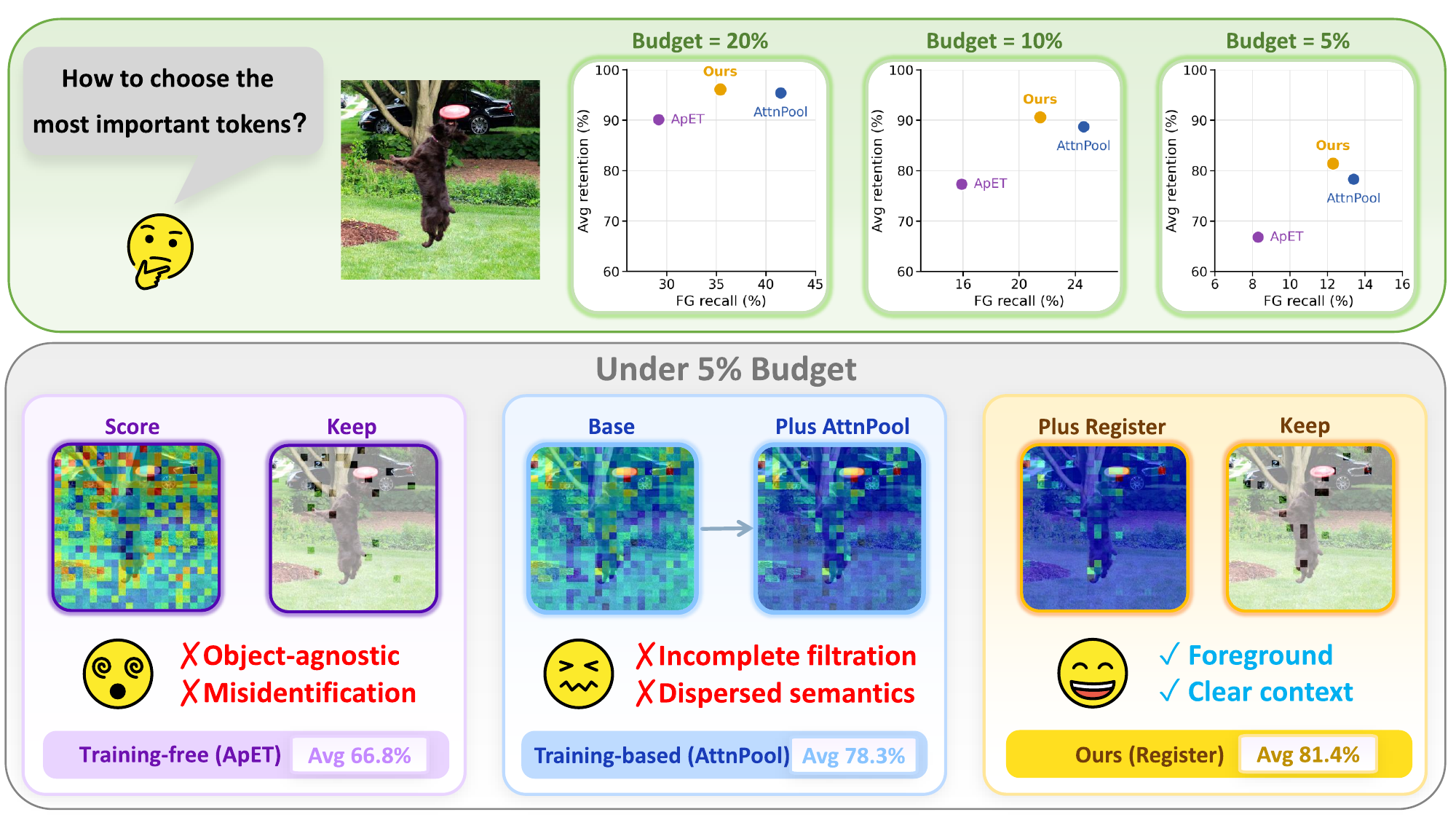}
\caption{Top: foreground recall against eight-benchmark average retention at three budgets on Qwen2.5-VL-7B. Bottom: token scores and 5\% keep maps, dropped tokens faded, badges giving the 5\% average retention. ApET's stage-1 criterion~\cite{ma2026apet} and the base majority-similarity score correlate at $-0.01$ yet miss the same dog.}
\label{fig:motivation}
\end{figure}

An importance scorer decides what to keep. Training-free scorers reuse model statistics, either attention patterns that suffer from attention sinks~\cite{chen2024fastv,xiao2024attention_sink} or similarity, diversity, and reconstruction criteria blind to task relevance~\cite{wen2025dart,alvar2025divprune,ma2026apet}. Learnable scorers~\cite{huang2025dynamicllava,zhu2025visionselector} train the selection end-to-end, yet still compute a token's score from its relations to \textit{other visual tokens}, and so measure its similarity to the majority rather than its importance. Tokens in homogeneous regions such as grass or sky are rated highly because they resemble many neighbors, while a dog in a meadow or a line of text is distinctive and discarded first, as Figure~\ref{fig:motivation} illustrates. Preserving foreground is not itself the objective, since background tokens also carry task-relevant information and aggregated global semantics~\cite{jiang2021alltokens,shi2026morethanregisters}. We call this failure mode \textbf{scoring-stage context blindness}: the scorer runs before the LLM and has no external reference against which to judge whether a token matters for the image as a whole.

An intuitive remedy is the classic global-token recipe: measure every token against a global summary of the image. We instantiate such content-derived anchors by average pooling and by attention pooling with a learnable query, in the spirit of a CLS token, and the remedy fails. At a 5\% budget the attention-pooling anchor averages 78.3\% retention, no better than the 78.9\% of a scorer with no external reference. Four anchors still trail a degenerate control that receives no anchor signal and averages 80.9\% over three training seeds. A summary is computed from the very statistics the scorer already aggregates, so its signals duplicate the local score and added capacity collapses onto one direction: content-derived anchors add redundancy, not reference.

We therefore propose \textbf{\method{}}, which anchors importance evaluation on a small set of \textbf{register tokens}: learnable directions that are \textit{independent of image content} and join the visual tokens in attention. Per-token adaptive gating folds each token's signals against the registers into a bounded multiplicative modulation of the base ranking. Because the registers are fixed across images, these signals depend on the token alone, whereas a content-derived summary feeds the base score back into the gate. The register embeddings also need not be trained: each stays at its random initialization through a full epoch, with per-direction cosine above 0.9998, while the effective keys are learned through the key projection. Over three training seeds, per-token gating delivers the tight-budget gain, which the zero-signal control matches, and registers keep the scorer closest to the anchor-free baseline at a 20\% budget. Scoring thus needs per-token gating rather than learned anchor content, and any reference the gating reads must carry no image statistics, a property random directions have for free.

On Qwen2.5-VL-7B, our scorer reaches 81.4\% average retention across eight benchmarks at a 5\% budget and 90.6\% at 10\%, 2.5 and 1.6 points above the strongest alternative scorer, with up to 2.23 times prefill speedup; over three seeds of both scorers the 5\% gain averages 1.9 points. The gains concentrate under such aggressive compression, and at 20\% our scorer is on par with the strongest alternative. The recipe transfers to LLaVA-OneVision-1.5-8B, supports a zero-cost per-image adaptive budget derived from score concentration, and extends to video on MVBench without video-specific training.

Our contributions are summarized as follows.
\begin{itemize}
    \item We identify and quantify \textbf{scoring-stage context blindness}: scorers that rate tokens by inter-token statistics conflate majority similarity with importance.
    \item We propose \textbf{\method{}}, to our knowledge the first scorer to use register tokens as content-independent references, combined with per-token adaptive gating and bounded multiplicative modulation.
    \item A controlled anchor study with three-seed controls shows that per-token gating carries the tight-budget gain, that content-derived anchors duplicate local statistics, and that register embeddings stay close to their random initialization.
    \item Our method attains state-of-the-art retention in the 5 to 10\% regime on Qwen2.5-VL, transfers to LLaVA-OneVision-1.5, ships a \textbf{zero-cost adaptive budget}, and extends to video.
\end{itemize}

\section{Related Work}

\subsection{Visual Token Compression}

Training-free methods reuse statistics of the pre-trained model. Attention-based approaches prune tokens with low LLM-internal attention~\cite{chen2024fastv}, CLS attention~\cite{yang2025visionzip}, attention sparsity~\cite{shang2025prumerge}, or re-weighted text-guided attention~\cite{zhu2026hawk}, and inherit attention sinks~\cite{xiao2024attention_sink}. Attention-free approaches score feature-space structure: duplication~\cite{wen2025dart}, diversity~\cite{alvar2025divprune}, bipartite merging~\cite{bolya2023tome}, filter-correlate-compress pipelines~\cite{han2026ficoco}, importance-diversity synergy~\cite{fang2026prunesid}, reconstruction error~\cite{ma2026apet}, and zeroth-order sensitivity~\cite{kim2026zooprune}. Learnable methods train the selection itself: Dynamic-LLaVA inside the LLM~\cite{huang2025dynamicllava}, ATP-LLaVA with a budget predictor~\cite{ye2025atpllava}, and VisionSelector as an external scorer with differentiable Top-K~\cite{zhu2025visionselector}; EvoComp trains a text-conditioned compressor with evolutionary supervision~\cite{song2026evocomp}, and MetaCompress unifies pruning and merging in a learnable projection~\cite{wang2026metacompress}. In every family the importance signal derives from the current input itself; no method measures tokens against a reference held fixed across inputs. We supply that reference and show it must be content-independent to help.

\subsection{Register Tokens}

\citet{darcet2024register} append learnable register tokens to a ViT to remove high-norm attention artifacts. \citet{sun2024massive} attribute the phenomenon to massive activations and read encoder-stage registers as fixed biases, and \citet{shi2026morethanregisters} trace the artifacts to lazy aggregation over background patches, a critique of artifact removal rather than of scoring-stage references. In compression, Victor compresses tokens \textit{into} registers~\cite{wen2024victor}. OccamToken thresholds attention against a test-time register inserted into a frozen VLM~\cite{li2026occamtoken}, a sink absorber read at inference rather than a trained scoring reference. HiPrune calls deep-layer high-attention patches register tokens~\cite{liu2026hiprune}, image patches rather than separate directions, and \citet{wang2026worserandom} show that random pruning \textit{decisions} can beat scored ones in deep LLM layers, a claim about where to prune. We deploy registers at the scoring stage as content-independent references trained under the downstream objective; their embeddings stay close to random initialization while the adaptation lives in the gating and projections.

\begin{figure*}[t]
\centering
\includegraphics[width=0.85\textwidth]{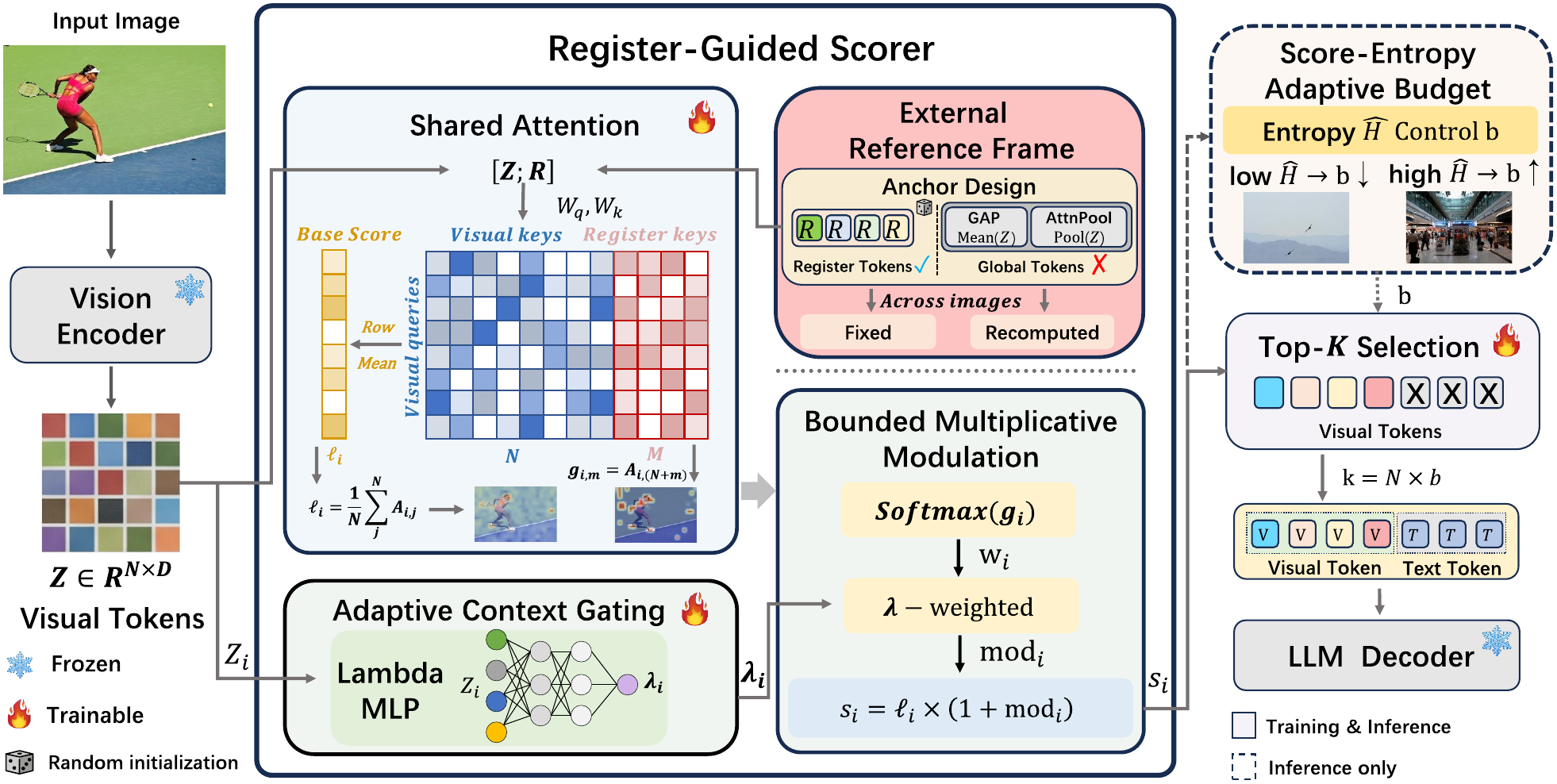}
\caption{Overview of \method{}: a lightweight 13.8M-parameter scorer between the frozen vision encoder and LLM, combining the base score $\ell_i$ with reference signals $g_{i,m}$ read against $M$ register anchors through one shared attention; only the visual-token query rows of $A$ are drawn. Content-derived anchors plugging into the same slot are ablated in Section~\ref{sec:anchor_study}.}
\label{fig:architecture}
\end{figure*}

\section{Method}

Figure~\ref{fig:architecture} overviews \method{}. A lightweight scorer sits between the frozen vision encoder and the frozen LLM and computes in three steps: (1)~visual tokens and a small set of content-independent register tokens enter one shared attention, which yields for every token a base score $\ell_i$ and $M$ reference signals $g_{i,m}$; (2)~a per-token gating network turns the signals into a bounded multiplicative modulation of $\ell_i$; (3)~Top-K selection passes the highest-scoring tokens to the LLM. The scorer reads only the image by design: one selection made before the LLM serves every question about the image, and prompt-conditioned routing is complementary and can be layered on top.

\subsection{Register Anchors and Reference Signals}

Given visual tokens $\mathbf{Z} = \{z_1, \ldots, z_N\} \in \mathbb{R}^{N \times D}$, the scorer assigns each token an importance score $s_i$, and Top-K selection keeps the $k = \lfloor N b \rfloor$ highest-scoring tokens under budget $b$. Prior learnable scorers share a majority-similarity principle: a token that attends strongly to many others summarizes a large neighborhood and is worth keeping~\cite{zhu2025visionselector}. We retain this signal as the base score (Equation~\ref{eq:local}). Yet a token dissimilar from the majority may be irrelevant noise or the single most task-critical object, and inter-token statistics alone cannot distinguish the two.

To resolve this ambiguity, we introduce $M$ register tokens $\mathbf{R} = \{r_1, \ldots, r_M\} \in \mathbb{R}^{M \times D}$ as content-independent reference anchors. Unlike a CLS token or any pooled summary, registers are not computed from the image; they are free directions in feature space, initialized randomly and decoupled from content. The registers are appended to the visual tokens, and one shared attention produces both the base score and the reference signals:
\begin{equation}\label{eq:attention}
    \mathbf{X} = [\mathbf{Z}; \mathbf{R}] \in \mathbb{R}^{(N+M) \times D}, \quad
    A = \frac{(\mathbf{X} W_q)(\mathbf{X} W_k)^\top}{\sqrt{d}},
\end{equation}
where $W_q, W_k \in \mathbb{R}^{D \times d}$ are learnable projections whose bias terms we omit. The matrix $A$ holds raw scaled logits: no softmax is taken over keys, since a softmax over the visual keys would make every $\ell_i$ equal $1/N$, and the only normalization of $A$ is the softmax over registers in Equation~\ref{eq:modulation}. From the visual-to-visual block of $A$ we take the base score
\begin{equation}\label{eq:local}
    \ell_i = \frac{1}{N}\sum_{j=1}^{N} A_{i,j},
\end{equation}
and from the visual-to-register block the reference signals
\begin{equation}
    g_{i,m} = A_{i,(N+m)},
\end{equation}
which measure how strongly token $i$ aligns with anchor direction $r_m$ after projection. Because the anchors do not move with image content, each signal $g_{i,m}$ depends on token $i$ alone, and the signals constitute a stable coordinate system: the same token property is measured against the same reference on every image, which content-derived anchors cannot offer. The shared attention makes the mechanism nearly free: the registers add only 14K parameters, 0.1\% of the scorer.

\subsection{Adaptive Context Gating}

Which register channels matter, and in which direction, varies from token to token, so a lightweight two-layer MLP predicts a per-token gating vector from the token feature,
\begin{equation}
    \boldsymbol{\lambda}_i = \tanh(\text{MLP}(z_i)) \in (-1, 1)^M,
\end{equation}
so every token independently decides the sign and strength with which each register channel enters its score. The signals are normalized across anchors by a softmax with temperature $\tau$ and combined with the gating into a modulation term:
\begin{equation}\label{eq:modulation}
    w_{i,m} = \text{softmax}(g_{i,:} / \tau)_m, \qquad
    \text{mod}_i = \sum_{m=1}^{M} \lambda_{i,m} \cdot w_{i,m}.
\end{equation}
The final score applies the modulation multiplicatively:
\begin{equation}\label{eq:score}
    s_i = \ell_i \times (1 + \text{mod}_i).
\end{equation}
Three properties make this formulation robust.

\textbf{Bounded.} Softmax constrains $w_{i,m} \in [0,1]$ with $\sum_m w_{i,m} = 1$ and $\tanh$ constrains $\lambda_{i,m} \in (-1,1)$, so $\text{mod}_i \in (-1,1)$ and scores cannot explode.

\textbf{Proportional.} The multiplicative form scales the base score, between zero and twofold, instead of adding an independent term, so the reference refines the ranking rather than overriding it; an additive form would let anchors promote tokens with near-zero $\ell_i$ arbitrarily high. In practice the modulation reorders tokens near the selection boundary rather than reviving low-scored ones.

\textbf{Graceful degradation.} As the gating drives $\text{mod}_i \to 0$, the scorer falls back to $\ell_i$ smoothly, so uninformative reference signals need not hurt the base ranking.

\subsection{The Anchor Design Space}\label{sec:anchor_space}

Equation~\ref{eq:score} accepts any anchor set $\mathbf{R}$, so the alternatives can be tested under one roof. Setting $\text{mod}_i \equiv 0$ recovers the anchor-free base scorer, which serves as the no-anchor baseline. Content-derived anchors instantiate the classic global-token recipe: \textbf{GAP} uses the mean of visual tokens as a single summary anchor. \textbf{AttnPool} derives anchors by attention pooling with learnable queries in the style of CoCa~\cite{yu2022coca} and Q-Former~\cite{li2023blip2}, with one or four anchors. For single-anchor variants the softmax over $M$ degenerates to a constant, so a sigmoid gate keeps the modulation bounded.

GAP with four anchors is algebraically degenerate in a useful way: four identical copies of the mean produce identical signals, and the softmax returns exactly one quarter for each. The modulation then reduces to the mean of $\boldsymbol{\lambda}_i$ with no anchor signal surviving. We denote this variant \textbf{$\lambda$-only} and use it as the zero-anchor-signal control. \textbf{Frozen} keeps register anchors fixed at their random initialization to separate the contribution of anchor learning from anchor existence. Finally, \textbf{linear heads} drop the registers and compute the signals directly as $g_{i,m} = z_i \cdot v_m / \sqrt{d}$ with free vectors $v_m$, an image-independent reference that bypasses the shared attention. All variants share the training protocol of our full method, so the anchor source is the only variable.

\subsection{Score-Concentration Adaptive Budget}\label{sec:adaptive_budget_method}

A fixed budget applies the same ratio to every image, yet some images concentrate their evidence in a few tokens while others spread it over many, and the scores reflect this at zero cost. We measure score concentration by the normalized entropy of the score vector $s \in \mathbb{R}^N$,
\begin{equation}
    p = \text{softmax}(s), \quad H = -\sum_{i=1}^{N} p_i \log p_i, \quad \hat{H} = \frac{H}{\log N},
\end{equation}
and set the per-image budget by linear interpolation:
\begin{equation}
    b = b_{\min} + (b_{\max} - b_{\min}) \times \hat{H}.
\end{equation}
This adds zero parameters and zero computation beyond the scores themselves, in contrast to trained budget predictors~\cite{ye2025atpllava}. The entropy is computed on raw scores without calibration, so it measures how concentrated the scores are rather than how complex the image is. Setting $b_{\min} = b_{\max}$ recovers the fixed-budget setting of the main experiments.

\subsection{Training}

Hard Top-K is non-differentiable. We adopt the differentiable Top-K of \citet{zhu2025visionselector}, which relaxes selection into a sigmoid soft mask $\mathbf{m}_{\text{soft}}$, and bridge the gap to the hard mask used at inference with a constraint loss:
\begin{equation}
    \mathcal{L}_{\text{total}} = \mathcal{L}_{\text{CE}} + \alpha_t \cdot \text{BCE}(\mathbf{m}_{\text{soft}}, \mathbf{m}_{\text{hard}}),
\end{equation}
where $\mathcal{L}_{\text{CE}}$ is the downstream cross-entropy and $\alpha_t$ anneals from $\alpha_{\text{start}}$ to $\alpha_{\text{end}}$ over training. Only the scorer is trained; the vision encoder and the LLM stay frozen. All scorer parameters, the registers included, are trained jointly with AdamW. Registers start from $r_m \sim \mathcal{N}(0, 0.25\,\mathbf{I})$, $W_q$ and $W_k$ from a zero-mean Gaussian with standard deviation $10^{-4}$, and the gating MLP, with 256 hidden units, from one with standard deviation 0.01.

\section{Experiments}

\begin{table*}[t]
\centering
\small
\begin{tabular}{@{}l|cccccccc|c@{}}
\hline
Method & POPE & MME & OCR & DocVQA & TextVQA & AI2D & MMMU & SciQA & Avg \\
 & F1 & Score & Score & ANLS & Acc. & Acc. & Acc. & Acc. & \\
\hline
\multicolumn{10}{c}{\textit{No compression, upper bound}} \\
Qwen2.5-VL-7B & 86.19 & 2342.2 & 838 & 94.33 & 82.84 & 93.59 & 50.78 & 87.26 & 100\% \\
\hline
\multicolumn{10}{c}{\textit{Budget = 5\%}} \\
FastV & 50.60 & 1691.2 & 317 & 42.57 & 58.58 & 71.24 & 44.89 & 80.57 & 67.7\% \\
DART & 63.97 & 1780.6 & 312 & 23.20 & 41.51 & 65.45 & \textbf{45.56} & 78.24 & 63.9\% \\
DivPrune & 70.13 & 1824.7 & 331 & 35.47 & 50.28 & 66.94 & 43.78 & 78.93 & 68.2\% \\
PruneSiD & 70.36 & 1852 & 286 & 23.47 & 33.38 & 65.45 & 43.44 & 77.44 & 63.0\% \\
ApET & \underline{75.05} & 1887.4 & 255 & 29.55 & 42.25 & 68.39 & \underline{45.11} & 80.07 & 66.8\% \\
\hdashline
Dynamic-LLaVA$^\dagger$ & 60.98 & 1795 & 426 & 48.15 & 40.98 & 65.51 & --- & 74.96 & --- \\
VisionSelector$^\dagger$ & 72.04 & \underline{1899.2} & \underline{509} & \underline{58.29} & \underline{67.61} & \underline{75.45} & 44.44 & \textbf{82.30} & \underline{78.9\%} \\
\textbf{Ours}$^\dagger$ & \textbf{76.33} & \textbf{2057.9} & \textbf{514} & \textbf{61.25} & \textbf{68.08} & \textbf{78.43} & \underline{45.11} & \underline{82.05} & \textbf{81.4\%} \\
\hline
\multicolumn{10}{c}{\textit{Budget = 10\%}} \\
FastV & 65.99 & 1940.9 & 440 & 58.64 & 70.83 & 75.74 & 45.78 & 81.95 & 78.1\% \\
PruMerge+ & 76.52 & 1948.6 & 417 & 42.08 & 56.87 & 71.08 & 45.22 & 81.56 & 74.2\% \\
VisionZip & 78.46 & 1944.0 & 404 & 48.29 & 55.94 & 73.09 & 45.44 & 82.60 & 75.4\% \\
DART & 71.91 & 1980.7 & 415 & 33.13 & 53.97 & 67.10 & \underline{46.44} & 81.85 & 71.8\% \\
DivPrune & 79.27 & 2015.7 & 477 & 54.04 & 64.65 & 72.80 & 46.00 & 82.15 & 79.1\% \\
PruneSiD & 79.77 & 1987 & 407 & 44.75 & 53.39 & 69.56 & \underline{46.44} & 81.85 & 74.7\% \\
ApET & \underline{79.79} & 2113.1 & 393 & 54.54 & 55.00 & 75.29 & 45.56 & 82.50 & 77.3\% \\
\hdashline
Dynamic-LLaVA$^\dagger$ & 70.80 & 1977.6 & 557 & 61.17 & 68.25 & 76.10 & 43.11 & 75.71 & 79.2\% \\
VisionSelector$^\dagger$ & 79.56 & \underline{2154.2} & \underline{644} & \underline{77.28} & \textbf{75.40} & \underline{84.91} & \underline{46.44} & \underline{83.84} & \underline{89.0\%} \\
\textbf{Ours}$^\dagger$ & \textbf{82.95} & \textbf{2200.6} & \textbf{663} & \textbf{79.03} & \underline{74.03} & \textbf{86.59} & \textbf{47.33} & \textbf{84.28} & \textbf{90.6\%} \\
\hline
\multicolumn{10}{c}{\textit{Budget = 20\%}} \\
FastV & 76.12 & 2152.7 & 597 & 75.99 & 78.01 & 82.35 & 49.00 & 82.75 & 88.2\% \\
PruMerge+ & 81.74 & 2219.3 & 562 & 61.09 & 68.72 & 77.62 & 46.11 & 83.79 & 84.3\% \\
VisionZip & 83.23 & 2168.9 & 591 & 74.75 & 72.03 & 82.32 & 47.00 & 84.68 & 87.9\% \\
DART & 80.16 & 2138.6 & 537 & 50.03 & 67.53 & 71.04 & 47.00 & 83.34 & 80.9\% \\
DivPrune & 83.55 & 2198.8 & 648 & 73.81 & 73.86 & 82.29 & 46.33 & 84.33 & 88.9\% \\
PruneSiD & \underline{84.38} & 2124 & 551 & 68.43 & 63.72 & 77.91 & 47.00 & 82.99 & 84.3\% \\
ApET & 82.98 & 2244.4 & 610 & 80.36 & 69.06 & 86.37 & \textbf{49.67} & 85.13 & 90.1\% \\
\hdashline
Dynamic-LLaVA$^\dagger$ & 77.22 & 2117.4 & 674 & 79.21 & 71.73 & 81.87 & 42.56 & 77.00 & 86.3\% \\
VisionSelector$^\dagger$ & 84.17 & \textbf{2290.8} & \textbf{774} & \textbf{89.74} & \textbf{80.00} & \underline{90.09} & 48.89 & \textbf{85.52} & \textbf{96.3\%} \\
\textbf{Ours}$^\dagger$ & \textbf{85.71} & \underline{2265.8} & \underline{770} & \underline{88.81} & \underline{78.32} & \textbf{90.93} & \underline{49.44} & \underline{85.28} & \underline{96.1\%} \\
\hline
\end{tabular}
\caption{Comparison on Qwen2.5-VL-7B across three budgets. Best in bold, second best underlined. Dashes mark unavailable entries, daggers learnable methods. ApET is reproduced under our protocol. Our rows are one training run; Table~\ref{tab:anchor_design} reports three seeds.}
\label{tab:main_7b}
\end{table*}

\subsection{Experimental Setup}

\textbf{Models and benchmarks.} We evaluate Qwen2.5-VL-7B~\cite{bai2025qwen25vl} on eight image benchmarks: POPE~\cite{li2023pope}, MME~\cite{fu2025mme}, OCRBench~\cite{liu2024ocrbench}, DocVQA~\cite{mathew2021docvqa}, TextVQA~\cite{singh2019textvqa}, AI2D~\cite{kembhavi2016ai2d}, MMMU~\cite{yue2024mmmu}, and ScienceQA~\cite{lu2022scienceqa}, plus MVBench~\cite{li2024mvbench} for video and LLaVA-OneVision-1.5-8B~\cite{an2025llavaonevision15} for cross-architecture validation. Average retention, abbreviated Avg, denotes the per-benchmark mean relative to the uncompressed model.

\textbf{Training.} One epoch on ChartQA~\cite{masry2022chartqa}, a 10\% subset of COCO~\cite{lin2014coco}, and OCR-VQA~\cite{mishra2019ocrvqa}, about 144K samples, with training budget $b{=}0.2$, $M{=}4$ registers, and $\tau{=}1.5$; remaining hyperparameters are in \supp{}. Training takes about five hours on two RTX 4090 GPUs.

\textbf{Baselines.} Training-free methods spanning attention-based and feature-space criteria: FastV~\cite{chen2024fastv}, PruMerge+~\cite{shang2025prumerge}, VisionZip~\cite{yang2025visionzip}, DART~\cite{wen2025dart}, DivPrune~\cite{alvar2025divprune}, PruneSiD~\cite{fang2026prunesid}, and the recent ApET~\cite{ma2026apet}. Learnable methods: VisionSelector~\cite{zhu2025visionselector}, which shares our training data, and Dynamic-LLaVA~\cite{huang2025dynamicllava}, the latter re-implemented by \citet{zhu2025visionselector}. The uncompressed row and the 10\% and 20\% rows of FastV, PruMerge+, VisionZip, DART, DivPrune and Dynamic-LLaVA are quoted from \citet{zhu2025visionselector}; all other entries are our own evaluation under the same LMMs-Eval protocol~\cite{zhang2025lmmseval}, with identical prompts and greedy decoding for all methods. We evaluate ApET at all three budgets although its official configuration specifies only 10\%.

\subsection{Main Results on Qwen2.5-VL-7B}

\textbf{The 5\% regime separates the methods most sharply.} The best training-free result at 5\% in Table~\ref{tab:main_7b} is DivPrune at 68.2\% average retention, and the recent ApET drops to 29.55 on DocVQA, less than half of our 61.25, because content-statistics criteria cannot locate sparse text tokens. Our method reaches 81.4\% average retention, 2.5 points above the strongest alternative scorer, with the largest single gain on MME at 158.7 points; over three training seeds of both scorers the margin averages 1.9 points and is positive in every seed. PruMerge+ and VisionZip run out of memory on most benchmarks at this budget and are omitted.

\textbf{The advantage persists at 10\%.} Average retention reaches 90.6\% against 89.0\% for the next-best method, led by a 3.39-point gain on POPE; over three seeds the margin narrows to 0.6 points and is negative in one seed. The single regression is TextVQA, 1.37 points behind the best learnable result.

\textbf{Gains concentrate where selection is hardest.} At 20\% our method still leads on POPE and AI2D over the strongest alternative, but MME falls 25.0 points short and average retention lands at 96.1\% against 96.3\%. When most tokens survive, the base ranking rarely errs at the margin, leaving the modulation little to fix. Every gated variant in Section~\ref{sec:anchor_study} shows the same budget dependence, so we position the method for the aggressive 5 to 10\% regime, where more than twofold speedup is realized.

\subsection{Anchor Design Study}\label{sec:anchor_study}

\begin{figure*}[t]
\centering
\includegraphics[width=\textwidth]{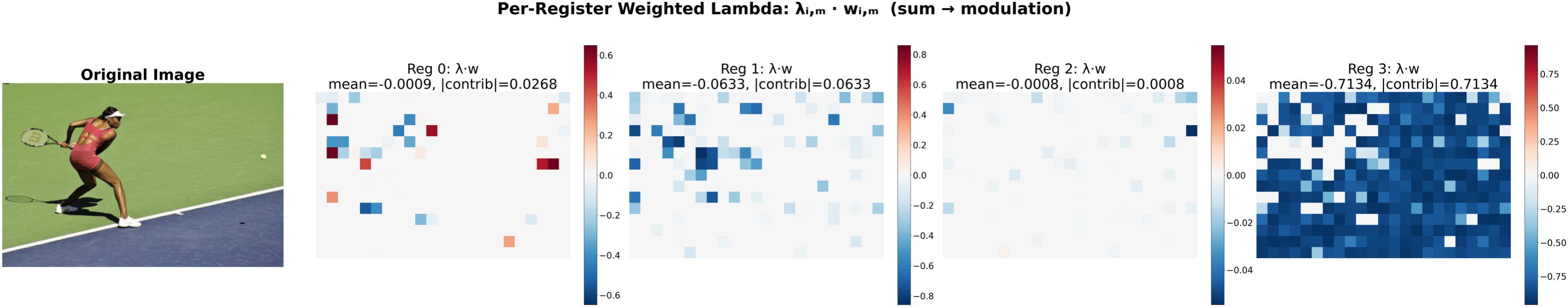}\\[2pt]
\includegraphics[width=\textwidth]{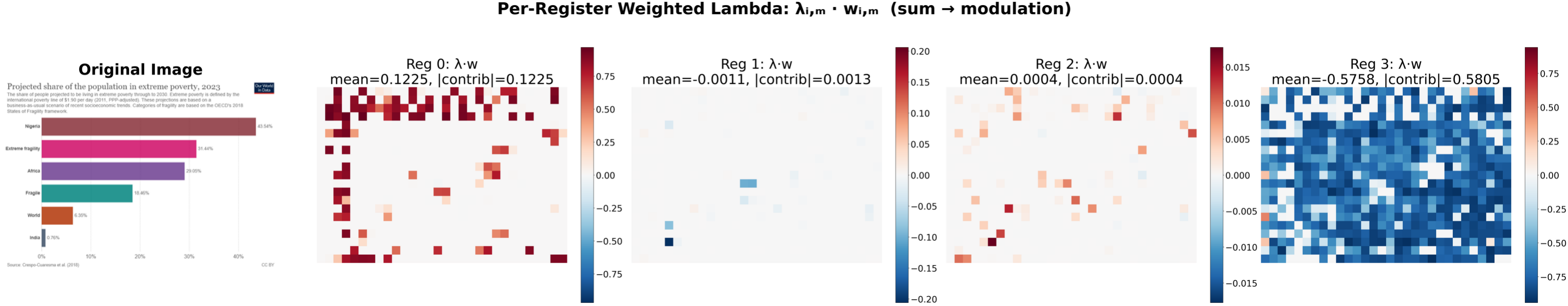}
\caption{Per-register modulation $\lambda_{i,m} \cdot w_{i,m}$. Top, natural scene: register 3 dominates at 0.71, register 1 is spatially selective at 0.06, register 0 gives sparse foreground boosts, and register 2 stays dormant. Bottom, chart: register 0 activates on text regions at 0.12 and register 1 shuts off to 0.001, a content-adaptive reconfiguration of the gating.}
\label{fig:lambda}
\end{figure*}

\begin{table}[t]
\centering
\small
\setlength{\tabcolsep}{5pt}
\begin{tabular}{@{}lccc@{}}
\toprule
Anchor design & @5\% & @10\% & @20\% \\
\midrule
\multicolumn{4}{@{}l}{\textit{Single run}} \\
No anchor & 78.9 & 89.0 & 96.3 \\
GAP, $M{=}1$ & 79.9 & 89.8 & 95.8 \\
AttnPool, $M{=}1$ & 78.3 & 88.7 & 95.4 \\
AttnPool, $M{=}4$ & 80.3 & 89.5 & 95.7 \\
$\lambda$-only & 81.6 & 90.2 & 95.4 \\
Frozen registers & 80.8 & 89.4 & 95.5 \\
Registers, ours & 81.4 & 90.6 & 96.1 \\
\midrule
\multicolumn{4}{@{}l}{\textit{Mean $\pm$ sd over three training seeds}} \\
No anchor & 79.0$\pm$0.5 & 89.4$\pm$0.6 & 95.9$\pm$0.3 \\
$\lambda$-only & 80.9$\pm$0.6 & 89.9$\pm$0.3 & 95.4$\pm$0.4 \\
Frozen registers & 80.4$\pm$1.1 & 89.2$\pm$1.1 & 95.3$\pm$0.8 \\
Registers, ours & 80.9$\pm$0.4 & 90.0$\pm$0.6 & 95.7$\pm$0.4 \\
\bottomrule
\end{tabular}
\caption{Anchor design study on Qwen2.5-VL-7B: average retention over the eight benchmarks. The seed statistics include the single run.}
\label{tab:anchor_design}
\end{table}

Table~\ref{tab:anchor_design} gives one run per anchor design of Section~\ref{sec:anchor_space} and, for four of them, statistics over three training seeds; \supp{} lists every run.

\textbf{Per-token gating carries the tight-budget gain.} The $\lambda$-only control keeps the gating but receives no anchor signal, yet it matches our scorer: over three seeds the two differ by 0.1, 0.1 and 0.3 points in our favor at 5\%, 10\% and 20\%, always within seed noise. Its single run holds the best 5\% average in the upper block, a 0.2-point lead resting on an MME score that the other two seeds do not reproduce. Every gated variant beats the anchor-free scorer at 5\% in every seed, by 1.9 points on average for our scorer, so the gating, not the anchors, is the source of the tight-budget gain. The registers add robustness instead: at 20\% our scorer stays within 0.2 points of the anchor-free scorer on average, whereas the $\lambda$-only and frozen controls fall 0.5 points below, a trend three seeds do not make significant.

\textbf{Content-derived anchors do not help.} No content-derived design exceeds the zero-signal control at tight budgets. The single attention-pooling anchor averages 78.3\% at 5\%, no better than the anchor-free scorer, and four pooled anchors recover part of the gap at 80.3\% but stay below the control's three-seed mean of 80.9\%. GAP with a sigmoid gate reaches 79.9\%, since its anchor signal equals $\ell$ exactly and only feeds the base score back into the gate. These rows are single runs, and the 0.6-point gap of AttnPool-M4 lies within one seed standard deviation of the control.

\textbf{Anchor content is not needed.} Freezing the four registers at their random initialization stays within seed noise of trained registers, 0.4 to 0.8 points lower on average, and the next section shows that even trained registers stay close to their initialization. Linear heads, whose signals are equally fixed across images but bypass the shared attention, match or exceed registers at tight budgets in a single run. Register tokens are therefore one parameterization of an image-independent reference: what the gating needs from its anchors is that they carry no image statistics.

\subsection{Why Content Summaries Fail as References}\label{sec:mechanism}

\begin{figure}[t]
\centering
\includegraphics[width=\columnwidth]{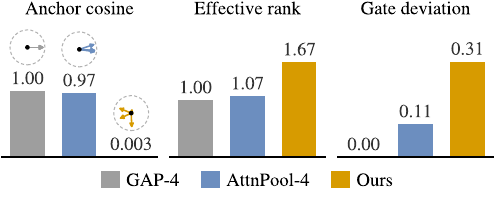}
\caption{Reference-signal diagnostics of the three four-anchor designs on 500 COCO images. Insets show the anchor directions projected onto each set's top two principal directions; angles are approximate in two dimensions.}
\label{fig:mechanism}
\end{figure}

\textbf{Content summaries duplicate what the scorer already has.} The single attention-pooling anchor produces signals whose correlation with the base score $\ell$ reaches 0.993 in magnitude (Figure~\ref{fig:mechanism}): measuring a token against a summary of all tokens returns its similarity to the majority, which is $\ell$ by another name. For average pooling the identity is exact, since the key of the mean token is the mean of the visual keys. With four pooled anchors the queries converge, anchor cosines approach unity, and the effective rank of the signal matrix stays at 1.07. Capacity does not help because every pooled anchor lives in the convex hull of token features; the ceiling is the image of the pooling operator, not the anchor count. The GAP-4 checkpoint confirms the exact degeneracy of Section~\ref{sec:anchor_space}.

\textbf{Register channels stay distinct but need not add information.} Our four anchors stay near-orthogonal, as random high-dimensional vectors do, and the effective rank of their signal matrix rises to 1.67 out of four. Distinct channels need not be informative, however: in three training runs every register channel correlates with $\ell$ at a magnitude of at least 0.58, and zeroing the least correlated one changes average retention by $+0.1$ and $0.0$ points at 5\% and 10\%. What separates registers from pooled anchors is the absence of image statistics, which Table~\ref{tab:anchor_design} isolates.

\textbf{Anchors remain at their random initialization.} Every register embedding keeps its saved initial direction, with per-direction cosine above 0.9998 in every checkpoint we analyzed and norm drift below 0.4\%. The initialization explains why: $W_q$ and $W_k$ start near zero, so the gradient reaching $r_m$ is scaled by $W_k$ and stays negligible, and the effective keys $r_m W_k$ are learned through $W_k$ instead. Four random high-dimensional vectors already form a near-orthogonal, balanced basis, and the insets of Figure~\ref{fig:mechanism} contrast it with the collapsed pooled anchors.

\textbf{Foreground evidence localizes the division of labor.} On COCO with instance masks, foreground precision of the kept tokens at a 5\% budget rises significantly from 45.6\% for the no-anchor scorer to 53.1\% for our method. Seed-paired retrains of both scorers reproduce a gain of 3.6 to 8.3 points, and recall rises from 10.3\% to 12.3\%; \supp{} gives the full grid. The $\lambda$-only control reaches 54.5\% and AttnPool-M1 56.6\%, so the foreground repair is accomplished almost entirely by the per-token gating $\boldsymbol{\lambda}$, not by any anchor. AttnPool-M1 attains the highest foreground coverage yet the lowest 5\% retention in the anchor study: foreground focus and task performance decouple. These measurements cover natural-scene foregrounds only, and the gain is consistent across seeds for large objects but not for small ones.

\textbf{The gating differentiates the fixed channels.} Because the anchor directions barely move, the functional differentiation resides in the learned projections and gating. Register 3 contributes about 85\% of the modulation as a uniform suppressor, register 1 suppresses selected regions of natural scenes, register 0 activates on foreground and on chart text, and register 2 stays dormant (Figure~\ref{fig:lambda}). The share of positively gated tokens rises from 17.5\% on natural scenes to 39.2\% on charts, so the same anchors serve different roles; \supp{} gives the census over five scenes.

\subsection{Design Ablations}\label{sec:ablation}

We ablate each design choice, with full grids in \supp{}. Only bounded multiplicative modulation is stable across budgets: additive combination with raw signals wins 0.8 points at 5\% through five-to-sevenfold score amplification but falls behind at 10\% and 20\%. Per-token gating beats one gating value shared by all tokens by 5.6 points at 5\%, and extra score-dependent gates cost 1.4 to 1.6 points. Four registers and $\tau{=}1.5$ give the best balance across budgets, and $M{=}4$ transfers unchanged to LLaVA-OneVision-1.5-8B and Qwen2.5-VL-3B. Removing the constraint loss costs 4.75 POPE points at 5\%.

\subsection{Efficiency and Extensions}

\textbf{Efficiency.} At the 5\% budget, prefill on DocVQA drops from 353\,ms to 158\,ms, a 2.23 times speedup ahead of DivPrune at 2.16 and FastV at 1.98, and the lead holds at every budget. End to end, generation takes 263, 277 and 301\,ms at 5, 10 and 20\% against 477\,ms without compression, the fastest of the compared methods at each budget. Peak memory falls from 17.31 to 15.78\,GiB at 5\%, within 0.03\,GiB of DivPrune. The scorer itself costs 2.1\,ms per image on inputs of about 4{,}900 visual tokens; \supp{} gives the full measurements.

\textbf{LLaVA-OneVision-1.5-8B.} We retrain both our scorer and the strongest alternative under the identical protocol on LLaVA-OneVision-1.5-8B~\cite{an2025llavaonevision15}, whose RICE-ViT encoder and Qwen3 language model differ from those of Qwen2.5-VL. Our scorer improves over the alternative on all eight benchmarks at 5\%, and its average retention leads by 3.2, 2.2 and 1.5 points at 5, 10 and 20\%; full numbers appear in \supp{}.

\textbf{Score-concentration adaptive budget.} With the budget bounded by $b_{\min}{=}0.05$ and $b_{\max}{=}0.10$, the realized average is 6.7 to 8.5\% per benchmark. Against a fixed budget re-evaluated at the same average, the adaptive budget gains 7.2 points on MME, 6 on OCRBench and 0.81 on AI2D, loses 0.56 on MMMU, and stays within 0.4 elsewhere.

\textbf{Video.} Without video-specific training the scorer transfers to MVBench, delivering the fastest prefill at both budgets while staying within 0.7 points of the best accuracy; the full comparison appears in \supp{}.

\section{Conclusion}

We presented \method{}, a learnable importance scorer for aggressive visual token compression. Existing scorers conflate majority similarity with importance, and content summaries cannot repair this because they duplicate what the scorer already aggregates. Our scorer instead modulates each token's base score by per-token gating over content-independent register anchors, which remain close to their random initialization. The gating supplies the tight-budget gain, which a control without anchor signal matches, and the registers contribute a reference free of image statistics rather than learned content. The gains concentrate under aggressive compression, with state-of-the-art retention in the 5 to 10\% regime at negligible overhead, and they transfer across architectures and extend to video. Two limitations remain. At a 20\% budget the advantage over the anchor-free scorer disappears. The scorer is also query-agnostic by design and leaves prompt-conditioned selection to methods layered on top; even so, its 5\% selection keeps an answer token for at least 96.4\% of 2{,}380 TextVQA questions with OCR-located answers. Budget-dependent modulation strength is a natural next step.

\clearpage
\bibliography{references}

\clearpage
% Technical appendix, appended by make_extended.py from appendix.tex.
\setcounter{topnumber}{4}
\setcounter{dbltopnumber}{3}
\setcounter{totalnumber}{6}
\renewcommand{\topfraction}{0.95}
\renewcommand{\dbltopfraction}{0.95}
\renewcommand{\textfraction}{0.03}
\renewcommand{\floatpagefraction}{0.8}
\renewcommand{\dblfloatpagefraction}{0.8}
\appendix
\section*{Technical Appendix}
\renewcommand{\thetable}{A\arabic{table}}
\setcounter{table}{0}
\renewcommand{\thefigure}{A\arabic{figure}}
\setcounter{figure}{0}
\newcounter{algorithm}
\renewcommand{\thealgorithm}{A\arabic{algorithm}}

\section{Training Details}\label{sec:training_details}

The scorer is trained for one epoch with AdamW, learning rate $5\times10^{-5}$, cosine decay after a 3\% warmup, no weight decay, gradient clipping at 1.0, and a global batch size of 256. Training images are resized to at most 50{,}176 pixels. The constraint weight $\alpha_t$ anneals linearly from 0.1 to 2.0 over training. Registers are initialized from $\mathcal{N}(0, 0.25\,\mathbf{I})$; the query and key projections, of width $d=1792$, from a zero-mean Gaussian with standard deviation $10^{-4}$; and the two-layer gating MLP, with 256 hidden units and GELU activation, from one with standard deviation 0.01. All biases start at zero. The remaining settings, including the training data, budget, register count, and temperature, are given in the main text.

Training uses 8 samples per device with gradient accumulation to reach the global batch, and one run takes about five hours on two NVIDIA RTX 4090 GPUs. Evaluation and efficiency measurements run on two RTX 4090 GPUs with 24\,GB memory each under Ubuntu 22.04, with PyTorch 2.6.0, Transformers 4.50.0, and FlashAttention 2.7.4, using the LMMs-Eval framework with greedy decoding. Each configuration in the main tables is trained once with seed 42, and the initial register embeddings are saved, which enables the initialization comparison reported in the main text.

\textbf{Baselines not evaluated.} EvoComp, HAWK, and MetaCompress had released no code when we ran our experiments, and the code of ZOO-Prune covers only LLaVA, so the main text discusses these methods without evaluating them.

\FloatBarrier
\section{Pseudocode}

Algorithm~\ref{alg:scorer} details the scorer forward pass, including the optional score-concentration adaptive budget, and Algorithm~\ref{alg:train} the training loop with differentiable Top-K and constraint annealing. Notation follows the main text, and bias terms of the projections are omitted.

\vspace{4pt}
\noindent\rule{\columnwidth}{0.4pt}
\refstepcounter{algorithm}\label{alg:scorer}
\textbf{Algorithm \thealgorithm:} \method{} forward pass
\vspace{2pt}
\begin{algorithmic}[1]
\REQUIRE Visual tokens $\mathbf{Z} \in \mathbb{R}^{N \times D}$, registers $\mathbf{R} \in \mathbb{R}^{M \times D}$
\REQUIRE Projections $W_q, W_k \in \mathbb{R}^{D \times d}$, gating MLP $f_\lambda$, temperature $\tau$
\ENSURE Importance scores $\mathbf{s} \in \mathbb{R}^{N}$
\STATE \textit{// Step 1: shared attention over visual tokens and registers}
\STATE $\mathbf{X} \leftarrow [\mathbf{Z}; \mathbf{R}] \in \mathbb{R}^{(N+M) \times D}$
\STATE $Q \leftarrow \mathbf{X} W_q$, \quad $K \leftarrow \mathbf{X} W_k$
\STATE $A \leftarrow Q K^\top / \sqrt{d} \in \mathbb{R}^{(N+M) \times (N+M)}$ \COMMENT{raw scaled logits, no softmax}
\STATE \textit{// Step 2: base score and reference signals}
\STATE $\ell_i \leftarrow \frac{1}{N}\sum_{j=1}^{N} A_{i,j}$ for $i = 1, \ldots, N$ \COMMENT{visual-to-visual block}
\STATE $g_{i,m} \leftarrow A_{i,(N+m)}$ for $i \le N$, $m \le M$ \COMMENT{visual-to-register block}
\STATE \textit{// Step 3: per-token adaptive gating}
\STATE $w_{i,m} \leftarrow \mathrm{softmax}(g_{i,:} / \tau)_m$ \COMMENT{the only softmax, over registers}
\STATE $\boldsymbol{\lambda}_i \leftarrow \tanh(f_\lambda(z_i)) \in (-1,1)^{M}$
\STATE $\mathrm{mod}_i \leftarrow \sum_{m=1}^{M} \lambda_{i,m} \, w_{i,m}$
\STATE \textit{// Step 4: bounded multiplicative modulation}
\STATE $s_i \leftarrow \ell_i \times (1 + \mathrm{mod}_i)$
\STATE \textit{// Step 5, optional: score-concentration adaptive budget at inference}
\STATE $\mathbf{p} \leftarrow \mathrm{softmax}(\mathbf{s})$; \quad $H \leftarrow -\textstyle\sum_i p_i \log p_i$; \quad $\hat{H} \leftarrow H / \log N$
\STATE $b \leftarrow b_{\min} + (b_{\max} - b_{\min}) \cdot \hat{H}$
\RETURN $\mathbf{s}$, \; $b$
\end{algorithmic}
\noindent\rule{\columnwidth}{0.4pt}

\vspace{8pt}
\noindent\rule{\columnwidth}{0.4pt}
\refstepcounter{algorithm}\label{alg:train}
\textbf{Algorithm \thealgorithm:} Training with differentiable Top-K
\vspace{2pt}
\begin{algorithmic}[1]
\REQUIRE Dataset $\mathcal{D}$, frozen vision encoder $\phi_{\mathrm{v}}$, frozen LLM $\phi_{\mathrm{llm}}$
\REQUIRE Scorer parameters $\Theta = \{W_q, W_k, \mathbf{R}, f_\lambda\}$
\REQUIRE Budget $b$, schedule $\alpha_{\text{start}} \to \alpha_{\text{end}}$, total steps $T$
\FOR{$t = 1$ \TO $T$}
\STATE Sample $(\mathbf{x}_{\mathrm{img}}, \mathbf{x}_{\mathrm{txt}}, \mathbf{y}) \sim \mathcal{D}$
\STATE $\mathbf{Z} \leftarrow \phi_{\mathrm{v}}(\mathbf{x}_{\mathrm{img}})$ \COMMENT{frozen}
\STATE $\mathbf{s} \leftarrow \mathrm{Scorer}(\mathbf{Z}; \Theta)$ \COMMENT{Algorithm~\ref{alg:scorer}}
\STATE $k \leftarrow \lfloor b N \rfloor$
\STATE \textit{// differentiable Top-K via sigmoid threshold binary search}
\STATE $lo \leftarrow -\max(\mathbf{s}) - 10$, \quad $hi \leftarrow -\min(\mathbf{s}) + 10$
\FOR{$j = 1$ \TO $64$}
\STATE $\theta \leftarrow (lo + hi)/2$; update $lo$ or $hi$ from $\textstyle\sum_i \sigma(s_i + \theta) \lessgtr k$
\ENDFOR
\STATE $\mathbf{m}_{\text{soft}} \leftarrow \sigma(\mathbf{s} + \theta)$
\STATE $\mathbf{m}_{\text{hard}} \leftarrow \mathbf{1}[i \in \mathrm{argtop\text{-}}k(\mathbf{s})]$ \COMMENT{detached, no gradient}
\STATE $\hat{\mathbf{Z}} \leftarrow \mathbf{m}_{\text{soft}} \odot \mathbf{Z}$ \COMMENT{soft token masking}
\STATE $\mathcal{L}_{\mathrm{CE}} \leftarrow \mathrm{CrossEntropy}(\phi_{\mathrm{llm}}(\hat{\mathbf{Z}}, \mathbf{x}_{\mathrm{txt}}), \mathbf{y})$
\STATE $\alpha_t \leftarrow \alpha_{\text{start}} + (\alpha_{\text{end}} - \alpha_{\text{start}}) \cdot t / T$
\STATE $\mathcal{L} \leftarrow \mathcal{L}_{\mathrm{CE}} + \alpha_t \cdot \mathrm{BCE}(\mathbf{m}_{\text{soft}}, \mathbf{m}_{\text{hard}})$
\STATE $\Theta \leftarrow \Theta - \eta \nabla_\Theta \mathcal{L}$ \COMMENT{vision encoder and LLM stay frozen}
\ENDFOR
\end{algorithmic}
\noindent\rule{\columnwidth}{0.4pt}

\FloatBarrier
\section{Training Seeds}\label{sec:seeds}

Table~\ref{tab:seeds} lists every training run behind the three-seed statistics of the anchor study, and Table~\ref{tab:seed_pairs} gives the paired differences by seed. Seed 42 is the run reported in the main tables; for the no-anchor scorer it is the released VisionSelector checkpoint, which shares our training data and recipe. Seeds 43 and 44 are additional runs with the same configuration.

The paired differences support three statements. All three gated variants exceed the no-anchor scorer at 5\% in every seed, by 1.4 to 1.9 points on average. Our scorer differs from the $\lambda$-only control, and from frozen registers, by less than two standard errors at every budget. At 20\% every gated variant falls below the no-anchor scorer on average, our scorer least, by 0.17 points against 0.50 for the $\lambda$-only control and 0.53 for frozen registers.

\begin{table}[!htb]
\centering
\small
\setlength{\tabcolsep}{3pt}
\begin{tabular}{@{}llcccc@{}}
\toprule
Design & $b$ & s42 & s43 & s44 & Mean $\pm$ sd \\
\midrule
\multirow{3}{*}{No anchor} & 5\% & 78.91 & 79.54 & 78.56 & 79.00 $\pm$ 0.50 \\
 & 10\% & 89.04 & 90.05 & 89.05 & 89.38 $\pm$ 0.58 \\
 & 20\% & 96.26 & 95.61 & 95.74 & 95.87 $\pm$ 0.35 \\
\midrule
\multirow{3}{*}{$\lambda$-only} & 5\% & 81.58 & 80.58 & 80.43 & 80.86 $\pm$ 0.62 \\
 & 10\% & 90.17 & 89.61 & 89.84 & 89.87 $\pm$ 0.28 \\
 & 20\% & 95.45 & 95.71 & 94.95 & 95.37 $\pm$ 0.38 \\
\midrule
\multirow{3}{*}{Frozen} & 5\% & 80.77 & 81.34 & 79.19 & 80.43 $\pm$ 1.11 \\
 & 10\% & 89.37 & 90.15 & 87.99 & 89.17 $\pm$ 1.10 \\
 & 20\% & 95.54 & 96.04 & 94.44 & 95.34 $\pm$ 0.82 \\
\midrule
\multirow{3}{*}{Ours} & 5\% & 81.44 & 80.66 & 80.71 & 80.94 $\pm$ 0.44 \\
 & 10\% & 90.60 & 89.55 & 89.74 & 89.96 $\pm$ 0.56 \\
 & 20\% & 96.13 & 95.70 & 95.27 & 95.70 $\pm$ 0.43 \\
\bottomrule
\end{tabular}
\caption{Average retention of every run in the seed study on Qwen2.5-VL-7B. Seed 42 is the reported run, for the no-anchor scorer the released VisionSelector checkpoint.}
\label{tab:seeds}
\end{table}

\begin{table}[!htb]
\centering
\small
\setlength{\tabcolsep}{3pt}
\begin{tabular}{@{}llccccc@{}}
\toprule
Difference & $b$ & s42 & s43 & s44 & Mean & SE \\
\midrule
\multirow{3}{*}{Ours $-$ $\lambda$-only} & 5\% & $-$0.14 & $+$0.09 & $+$0.28 & $+$0.07 & 0.12 \\
 & 10\% & $+$0.43 & $-$0.06 & $-$0.10 & $+$0.09 & 0.17 \\
 & 20\% & $+$0.68 & $-$0.01 & $+$0.31 & $+$0.33 & 0.20 \\
\midrule
\multirow{3}{*}{Ours $-$ frozen} & 5\% & $+$0.68 & $-$0.67 & $+$1.52 & $+$0.51 & 0.64 \\
 & 10\% & $+$1.23 & $-$0.60 & $+$1.76 & $+$0.79 & 0.71 \\
 & 20\% & $+$0.59 & $-$0.35 & $+$0.82 & $+$0.36 & 0.36 \\
\midrule
\multirow{3}{*}{Ours $-$ no anchor} & 5\% & $+$2.53 & $+$1.12 & $+$2.15 & $+$1.94 & 0.42 \\
 & 10\% & $+$1.55 & $-$0.50 & $+$0.69 & $+$0.58 & 0.59 \\
 & 20\% & $-$0.13 & $+$0.09 & $-$0.47 & $-$0.17 & 0.16 \\
\midrule
\multirow{3}{*}{$\lambda$-only $-$ no anchor} & 5\% & $+$2.67 & $+$1.03 & $+$1.88 & $+$1.86 & 0.47 \\
 & 10\% & $+$1.12 & $-$0.44 & $+$0.79 & $+$0.49 & 0.48 \\
 & 20\% & $-$0.81 & $+$0.10 & $-$0.79 & $-$0.50 & 0.30 \\
\midrule
\multirow{3}{*}{Frozen $-$ no anchor} & 5\% & $+$1.86 & $+$1.79 & $+$0.64 & $+$1.43 & 0.40 \\
 & 10\% & $+$0.33 & $+$0.10 & $-$1.07 & $-$0.21 & 0.43 \\
 & 20\% & $-$0.72 & $+$0.44 & $-$1.30 & $-$0.53 & 0.51 \\
\bottomrule
\end{tabular}
\caption{Paired differences in average retention by seed, with the mean and its standard error over the three seeds.}
\label{tab:seed_pairs}
\end{table}

\FloatBarrier
\section{Register Interventions and Linear Heads}\label{sec:interventions}

Two interventions on a trained checkpoint of our scorer test whether the four distinct register directions matter at inference. Replacing the four registers by their mean makes the four keys identical, so the softmax weights become uniform and the trained scorer reduces to the $\lambda$-only form; relative to the same checkpoint, average retention changes by $+0.5$, $+0.1$, and $+0.3$ points at 5\%, 10\%, and 20\%. Zeroing the gating of the register channel least correlated with $\ell$ changes it by $+0.1$ and $0.0$ points at 5\% and 10\%. Neither intervention hurts, so the trained scorer does not depend on its four directions being distinct at inference.

Linear heads replace the registers by free vectors $v_m$ with logits $z_i \cdot v_m / \sqrt{d}$, which are fixed across images like the registers but bypass the shared attention. A single run reaches 81.9, 90.1, and 95.4\% at 5\%, 10\%, and 20\%, against 80.9, 90.0, and 95.7\% for our scorer over three seeds. It supports the reading of the main text that register tokens are one parameterization of an image-independent reference among several.

\FloatBarrier
\section{Selection-Level Analyses}\label{sec:selection}

All analyses in this section use three training runs of our scorer and compare each with a no-anchor scorer trained from the same seed, on the 500 COCO images of the foreground analysis unless stated otherwise.

\textbf{Object size.} Table~\ref{tab:size} reports, for each COCO size class, the change in the share of annotated objects that keep at least one token. Large objects gain in every seed and at every budget, by 4.8 to 5.6 points at 5\%. Small and medium objects show no consistent change across seeds, so the register scorer gives no reliable gain on very small objects.

\begin{table}[!htb]
\centering
\small
\setlength{\tabcolsep}{4pt}
\begin{tabular}{@{}llccc@{}}
\toprule
Objects & $b$ & s42 & s43 & s44 \\
\midrule
\multirow{3}{*}{Small, 1{,}426} & 5\% & $+$0.1 & $+$3.2 & $-$0.8 \\
 & 10\% & $+$2.9 & $+$4.2 & $-$0.6 \\
 & 20\% & $+$5.8 & $+$5.5 & $-$0.8 \\
\midrule
\multirow{3}{*}{Medium, 1{,}269} & 5\% & $+$3.8 & $-$0.6 & $-$0.4 \\
 & 10\% & $+$4.6 & $-$1.1 & $+$0.2 \\
 & 20\% & $+$4.9 & $-$0.9 & $-$0.8 \\
\midrule
\multirow{3}{*}{Large, 931} & 5\% & $+$4.8 & $+$4.9 & $+$5.6 \\
 & 10\% & $+$4.2 & $+$2.6 & $+$3.7 \\
 & 20\% & $+$1.8 & $+$1.2 & $+$1.7 \\
\bottomrule
\end{tabular}
\caption{Change in the share of COCO objects keeping at least one token, our scorer minus the no-anchor scorer of the same seed, in points. Size classes follow COCO, with object counts.}
\label{tab:size}
\end{table}

\textbf{Promoted tokens.} At a 5\% budget the modulation changes 7.5 to 16.2\% of the selection relative to the base score alone. The tokens it promotes sit at a median base-score percentile of 0.94 to 0.95, and at most 0.1\% of them lie below the median. The share below the median rises to at most 1.8\% at 10\% and up to 17.5\% at 20\%, as the selection boundary moves down the ranking. The modulation thus reorders tokens near the boundary rather than reviving tokens deep in the tail.

\textbf{Answer tokens on TextVQA.} On 2{,}380 TextVQA validation questions whose answer can be located among the official OCR boxes, the 5\% selection of our scorer keeps at least one answer token for 96.4, 98.0, and 98.2\% of questions across the three seeds, against 96.7, 97.6, and 97.6\% for the no-anchor scorer. The base score of our scorer alone drops every answer token for 8.2, 3.9, and 2.9\% of questions; the modulation recovers 58.2, 50.5, and 41.2\% of these and loses at most 0.14\% of the questions the base score keeps.

\textbf{Score concentration.} On the 500 COCO images, the normalized score entropy of our scorer correlates with the number of annotated objects at a Spearman coefficient of $-0.04$ to $-0.01$ and with the foreground ratio at 0.02 to 0.09 across seeds, while it correlates at 0.69 to 0.73 with the entropy of z-scored scores. The entropy therefore tracks the shape of the score distribution rather than image complexity.

\FloatBarrier
\section{Anchor Geometry}

\begin{figure}[!htb]
\centering
\includegraphics[width=0.48\columnwidth]{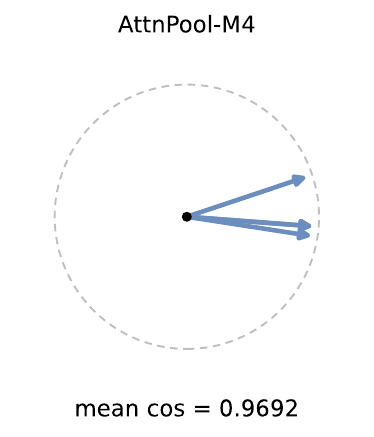}\hfill
\includegraphics[width=0.48\columnwidth]{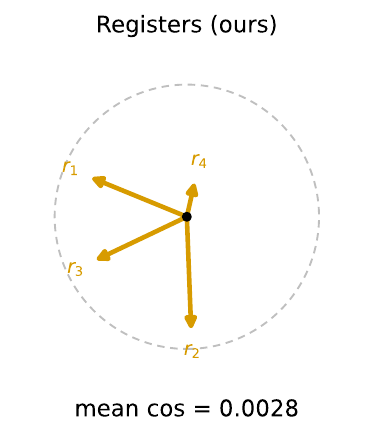}
\caption{Anchor directions projected onto each set's top two principal directions. The four AttnPool-M4 anchors collapse into one bundle; our four registers stay spread. Angles are approximate in two dimensions.}
\label{fig:geometry_appendix}
\end{figure}

Figure~\ref{fig:geometry_appendix} enlarges the direction insets of the mechanism figure in the main text: the trained anchor directions of AttnPool-M4 and of our register scorer, projected onto each set's top two principal directions.

\FloatBarrier
\section{Foreground Coverage Details}

Table~\ref{tab:fg_coverage} reports foreground recall and precision for all scoring methods under one protocol: one script, one seed, and the same 500 COCO images with instance masks. Foreground coverage is a descriptive proxy rather than a quality ranking: AttnPool-M1 attains the highest coverage yet the lowest 5\% retention in the anchor study, the decoupling discussed in the main text.

The ordering among the remaining methods is stable across budgets. DivPrune stays flat near 27\% precision at every budget, the signature of a diversity objective that spreads kept tokens uniformly regardless of how many are kept. The reconstruction criterion of ApET recovers part of the foreground, 40.9\% precision at 5\%. The learnable scorers recover most of it: our method reaches 53.1\% against 45.6\% for VisionSelector, and the gap persists at the looser budgets. For all methods except DivPrune, precision declines as the budget widens, since once the foreground is nearly exhausted the additional slots necessarily go to background.

\begin{table}[!htb]
\centering
\small
\setlength{\tabcolsep}{3pt}
\renewcommand{\arraystretch}{1.12}
\begin{tabular}{@{}l ccc ccc@{}}
\toprule
 & \multicolumn{3}{c}{FG recall (\%)} & \multicolumn{3}{c}{FG precision (\%)} \\
\cmidrule(lr){2-4} \cmidrule(lr){5-7}
Method & @5\% & @10\% & @20\% & @5\% & @10\% & @20\% \\
\midrule
DivPrune & 4.6 & 9.4 & 18.7 & 27.2 & 27.4 & 27.6 \\
ApET & 8.3 & 15.9 & 29.2 & 40.9 & 39.9 & 38.1 \\
VisionSelector & 10.3 & 18.6 & 32.0 & 45.6 & 42.2 & 38.4 \\
AttnPool-M1 & 13.4 & 24.6 & 41.5 & 56.6 & 53.8 & 49.4 \\
Ours & 12.3 & 21.5 & 35.4 & 53.1 & 48.5 & 42.7 \\
\bottomrule
\end{tabular}
\caption{Foreground coverage on 500 COCO images. Recall is the fraction of foreground tokens kept; precision the fraction of kept tokens on foreground.}
\label{tab:fg_coverage}
\end{table}

Table~\ref{tab:fg_seeds} repeats the precision measurement on seed-paired retrains. Our scorer exceeds the no-anchor scorer of the same seed at every budget and in every seed, by 3.6 to 8.3 points at 5\%, and the $\lambda$-only control reaches the same level as our scorer, again placing the foreground repair in the per-token gating.

\begin{table}[!htb]
\centering
\small
\setlength{\tabcolsep}{3.5pt}
\begin{tabular}{@{}lccc@{}}
\toprule
Scorer & @5\% & @10\% & @20\% \\
\midrule
No anchor & 46.7/46.6/44.9 & 43.0/42.9/41.3 & 39.2/38.8/38.0 \\
$\lambda$-only & 53.4/54.0/--- & 48.4/49.3/--- & 42.1/43.4/--- \\
Ours & 50.3/54.9/51.5 & 45.9/49.5/47.0 & 40.6/42.4/40.2 \\
\bottomrule
\end{tabular}
\caption{Foreground precision in percent on three training runs of each scorer, by seed.}
\label{tab:fg_seeds}
\end{table}

\FloatBarrier
\section{Gating Behavior across Content Types}

\begin{figure*}[!htb]
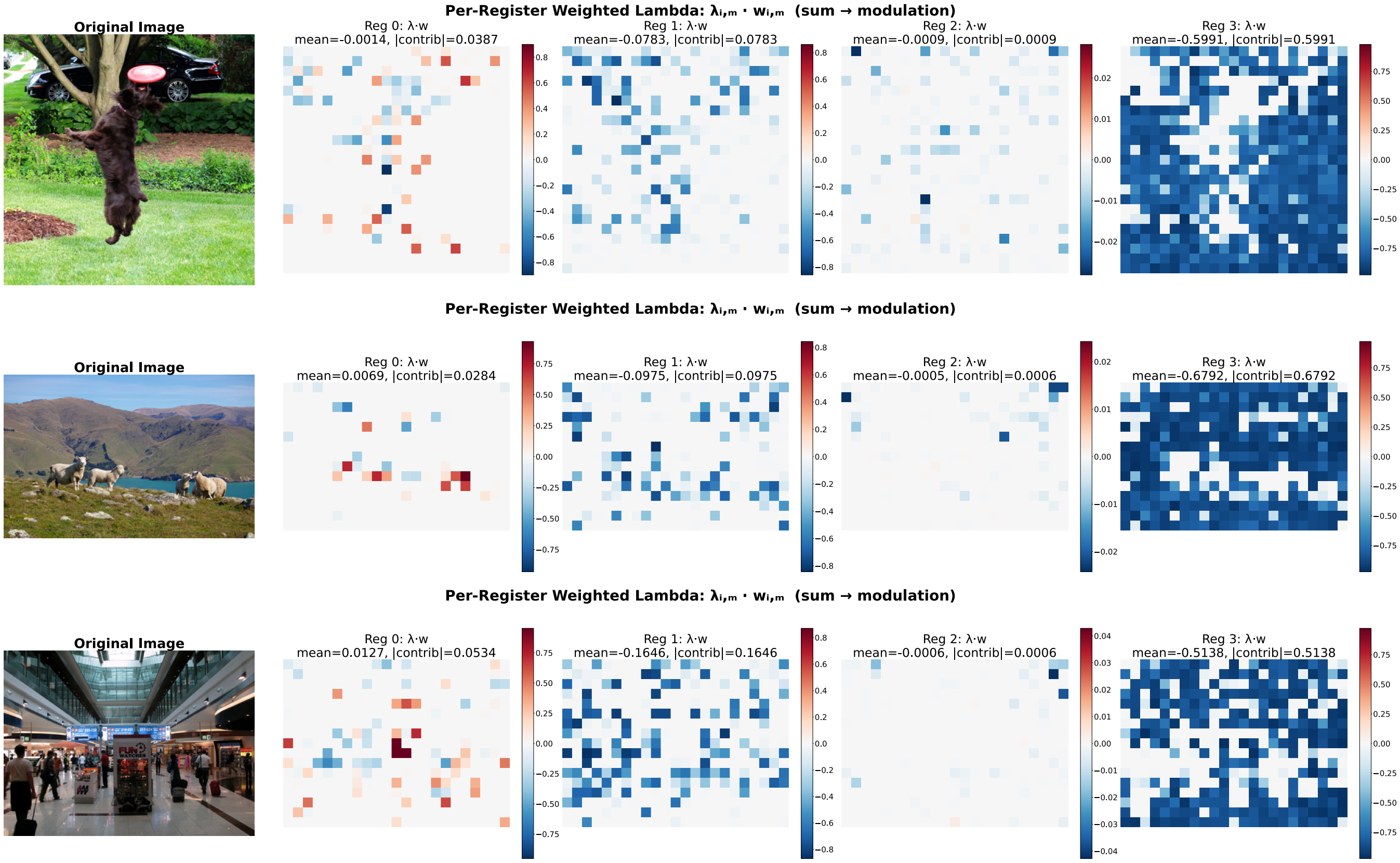

\centering
\includegraphics[width=\textwidth]{figures/supp_weighted_lambda_action.pdf}\\[4pt]
\includegraphics[width=\textwidth]{figures/supp_weighted_lambda_sheep.pdf}\\[4pt]
\includegraphics[width=\textwidth]{figures/supp_weighted_lambda_airport.pdf}
\caption{Per-register modulation $\lambda_{i,m} \cdot w_{i,m}$ on three additional scenes at $\tau{=}1.5$. Red marks positive modulation, blue negative.}
\label{fig:supp_weighted_lambda}
\end{figure*}

Because the anchor directions barely move, the functional differentiation resides in the learned projections and gating, and it appears as a three-tier hierarchy. We measure each register's effective contribution as the gated modulation magnitude $|\lambda_{i,m} \cdot w_{i,m}|$ averaged over tokens, across the two scenes of Figure 3 in the main text and the three scenes of Figure~\ref{fig:supp_weighted_lambda}. Register 3 is the dominant suppressor, contributing about 85\% of total modulation with uniformly negative gating on both natural scenes and charts. Register 1 is a spatially selective suppressor, concentrated on selected regions of natural scenes and collapsing to 0.001 on charts. Register 0 is a content-adaptive activator, giving sparse foreground boosts on natural scenes and text-region activation on charts with 91\% positive gating. Register 2 remains dormant below 0.001. The fraction of positively gated tokens reconfigures from 17.5\% on natural scenes to 39.2\% on charts, so the same fixed anchors serve opposite roles through the learned gating and projections.

Three factors plausibly drive the differentiation. Softmax normalization imposes zero-sum competition among register channels, pushing them toward complementary token populations, and once three channels cover complementary roles the fourth is marginalized. Four channels serving hundreds to thousands of tokens form an information bottleneck that rewards complementary roles. Heterogeneous training data spanning natural scenes, charts, and text-heavy images supplies the gradients for content-conditional reconfiguration.

Figure~\ref{fig:supp_weighted_lambda} shows the per-register modulation maps of the three additional scenes. The three-tier hierarchy generalizes: register 3 supplies the dominant suppression, register 0 activates on foreground and text regions, and register 2 stays dormant.

\FloatBarrier
\section{Design Ablation Details}

Tables~\ref{tab:design_ablation} through~\ref{tab:supp_constraint} give the full grids behind the design ablations of the main text: combination and normalization, gating, softmax temperature, register count, and constraint loss. Each row is a single training run.

\begin{table*}[!t]
\centering
\small
\setlength{\tabcolsep}{6pt}
\renewcommand{\arraystretch}{1.12}
\begin{tabular}{@{}l|ccccccc|c@{}}
\hline
Variant & POPE & MME & OCR & DocVQA & AI2D & MMMU & SciQA & Avg \\
\hline
\multicolumn{9}{c}{\textit{Budget = 5\%}} \\
Additive, raw & \textbf{77.85} & \textbf{2074.8} & 520 & \textbf{61.26} & 76.62 & \textbf{46.78} & 82.55 & \textbf{82.1\%} \\
Additive, softmax & 74.80 & 1971.2 & 511 & 57.98 & \textbf{76.65} & 44.89 & 81.71 & 79.6\% \\
Multiplicative, softmax & 75.70 & 2067.0 & \textbf{535} & 60.14 & 76.46 & 45.67 & \textbf{82.65} & 81.3\% \\
\hline
\multicolumn{9}{c}{\textit{Budget = 10\%}} \\
Additive, raw & \textbf{83.01} & \textbf{2236.8} & 655 & \textbf{78.58} & 84.29 & \textbf{48.11} & 83.74 & 90.6\% \\
Additive, softmax & 80.63 & 2209.6 & 635 & 76.72 & \textbf{85.17} & 46.78 & 83.74 & 89.2\% \\
Multiplicative, softmax & 82.28 & 2220.1 & \textbf{670} & 78.21 & 84.52 & 47.33 & \textbf{84.88} & \textbf{90.8\%} \\
\hline
\multicolumn{9}{c}{\textit{Budget = 20\%}} \\
Additive, raw & 85.69 & \textbf{2300.2} & \textbf{753} & 88.19 & 89.60 & 47.44 & \textbf{85.37} & 95.4\% \\
Additive, softmax & 84.93 & 2292.7 & 752 & 87.79 & \textbf{90.28} & 48.11 & 84.63 & 95.3\% \\
Multiplicative, softmax & \textbf{85.71} & 2284.8 & 749 & \textbf{88.90} & 90.00 & \textbf{49.00} & 85.13 & \textbf{96.4\%} \\
\hline
\end{tabular}
\caption{Combination and normalization ablation on Qwen2.5-VL-7B over the seven benchmarks excluding TextVQA, unavailable for the additive-raw variant. The multiplicative-raw variant diverges during training. Best in bold.}
\label{tab:design_ablation}
\end{table*}

The additive raw variant is strongest at the tightest budget with 82.1 but falls a full point behind the multiplicative form at 20\%. Raw register attention is unbounded and amplifies scores by five to seven times, which distorts the base ranking once selection extends beyond the sharpest peaks. Applying a softmax inside the additive form removes the amplification together with most of the benefit. The correction shrinks to a few percent of the score scale and is drowned out, making this cell the weakest at every budget. The multiplicative raw combination diverges during training, since the product of two unbounded terms explodes. Only the bounded multiplicative form with softmax normalization holds its gains across the full budget range.

\begin{table*}[!t]
\centering
\small
\setlength{\tabcolsep}{6pt}
\renewcommand{\arraystretch}{1.12}
\begin{tabular}{@{}l|cccccccc|c@{}}
\hline
Gating & POPE & MME & OCR & DocVQA & TextVQA & AI2D & MMMU & SciQA & Avg \\
\hline
\multicolumn{10}{c}{\textit{Budget = 5\%}} \\
Shared gating & 74.08 & 1951 & 448 & 56.34 & 50.24 & 75.26 & 44.44 & \textbf{83.09} & 75.8\% \\
Score-aware & 75.21 & 1990 & 510 & 55.46 & 66.61 & 76.88 & \textbf{46.56} & 81.61 & 80.0\% \\
Margin-based & 74.42 & 1971 & 507 & 59.84 & 63.76 & 77.91 & 44.78 & \textbf{83.09} & 79.8\% \\
Per-token $\boldsymbol{\lambda}$, ours & \textbf{76.33} & \textbf{2058} & \textbf{514} & \textbf{61.25} & \textbf{68.08} & \textbf{78.43} & 45.11 & 82.05 & \textbf{81.4\%} \\
\hline
\multicolumn{10}{c}{\textit{Budget = 10\%}} \\
Shared gating & 80.77 & 2158 & 618 & 75.51 & 67.56 & 84.23 & \textbf{47.89} & 84.13 & 87.7\% \\
Score-aware & 81.76 & 2185 & 644 & 74.44 & 73.89 & 85.88 & 47.78 & \textbf{84.38} & 89.5\% \\
Margin-based & 81.15 & \textbf{2202} & 655 & 77.47 & 71.89 & 86.46 & 47.11 & 83.79 & 89.6\% \\
Per-token $\boldsymbol{\lambda}$, ours & \textbf{82.95} & 2201 & \textbf{663} & \textbf{79.03} & \textbf{74.03} & \textbf{86.59} & 47.33 & 84.28 & \textbf{90.6\%} \\
\hline
\multicolumn{10}{c}{\textit{Budget = 20\%}} \\
Shared gating & 84.38 & \textbf{2312} & 748 & 87.95 & 77.72 & 90.28 & 48.67 & \textbf{85.92} & 95.5\% \\
Score-aware & 85.03 & 2291 & 759 & 89.19 & \textbf{78.45} & 90.84 & 48.33 & 85.08 & 95.8\% \\
Margin-based & 84.68 & 2268 & 760 & \textbf{89.57} & 77.20 & 90.41 & 48.00 & 84.88 & 95.3\% \\
Per-token $\boldsymbol{\lambda}$, ours & \textbf{85.71} & 2266 & \textbf{770} & 88.81 & 78.32 & \textbf{90.93} & \textbf{49.44} & 85.28 & \textbf{96.1\%} \\
\hline
\end{tabular}
\caption{Gating ablation on Qwen2.5-VL-7B. Best in bold.}
\label{tab:supp_gating}
\end{table*}

The shared variant uses one gating value for all tokens and collapses TextVQA by 17.84 points at 5\%, since a single value cannot separate foreground from background. Score-aware gating scales the modulation by the min-max normalized base score, and margin-based gating by the distance of the base score from its mean in units of its standard deviation. Both stack on top of the per-token gating and lose 1.4 to 1.6 points at 5\%, with the largest losses on DocVQA, TextVQA, and MME.

\begin{table*}[!t]
\centering
\small
\setlength{\tabcolsep}{6pt}
\renewcommand{\arraystretch}{1.12}
\begin{tabular}{@{}l|cccccccc|c@{}}
\hline
Config & POPE & MME & OCR & DocVQA & TextVQA & AI2D & MMMU & SciQA & Avg \\
\hline
\multicolumn{10}{c}{\textit{Budget = 5\%}} \\
BL & 72.04 & 1899 & 509 & 58.29 & 67.61 & 75.45 & 44.44 & 82.30 & 78.9\% \\
$\tau{=}0.5$ & 75.33 & 2043 & 514 & 60.75 & 67.81 & 76.23 & \textbf{45.89} & \textbf{82.65} & 81.1\% \\
$\tau{=}1.0$ & 75.70 & \textbf{2067} & \textbf{535} & 60.14 & \textbf{68.21} & 76.46 & 45.67 & \textbf{82.65} & \textbf{81.5\%} \\
$\tau{=}1.5$, adopted & \textbf{76.33} & 2058 & 514 & \textbf{61.25} & 68.08 & \textbf{78.43} & 45.11 & 82.05 & 81.4\% \\
$\tau{=}2.0$ & 75.58 & 2048 & 528 & 60.13 & 67.25 & 77.33 & 44.78 & 81.46 & 80.9\% \\
\hline
\multicolumn{10}{c}{\textit{Budget = 10\%}} \\
BL & 79.56 & 2154 & 644 & 77.28 & 75.40 & 84.91 & 46.44 & 83.84 & 89.0\% \\
$\tau{=}0.5$ & 81.95 & 2201 & 666 & 77.88 & 74.06 & 85.14 & \textbf{47.78} & 83.29 & 90.1\% \\
$\tau{=}1.0$ & 82.28 & \textbf{2220} & \textbf{670} & 78.21 & \textbf{74.74} & 84.52 & 47.33 & \textbf{84.88} & 90.5\% \\
$\tau{=}1.5$, adopted & \textbf{82.95} & 2201 & 663 & \textbf{79.03} & 74.03 & \textbf{86.59} & 47.33 & 84.28 & \textbf{90.6\%} \\
$\tau{=}2.0$ & 81.63 & 2206 & 654 & 78.30 & 73.52 & 85.78 & 47.00 & 83.69 & 89.9\% \\
\hline
\multicolumn{10}{c}{\textit{Budget = 20\%}} \\
BL & 84.17 & 2291 & 774 & 89.74 & 80.00 & 90.09 & 48.89 & 85.52 & 96.3\% \\
$\tau{=}0.5$ & 85.21 & 2267 & \textbf{772} & 88.65 & 78.43 & 90.22 & \textbf{49.78} & \textbf{85.42} & \textbf{96.1\%} \\
$\tau{=}1.0$ & \textbf{85.71} & \textbf{2285} & 749 & \textbf{88.90} & \textbf{78.62} & 90.00 & 49.00 & 85.13 & 95.7\% \\
$\tau{=}1.5$, adopted & \textbf{85.71} & 2266 & 770 & 88.81 & 78.32 & \textbf{90.93} & 49.44 & 85.28 & \textbf{96.1\%} \\
$\tau{=}2.0$ & 85.00 & \textbf{2285} & 748 & 88.85 & 77.97 & 90.64 & 49.33 & 85.28 & 95.7\% \\
\hline
\end{tabular}
\caption{Softmax temperature ablation on Qwen2.5-VL-7B. BL denotes the no-register scorer. Best in bold, excluding BL.}
\label{tab:supp_tau}
\end{table*}

The sharpest softmax at $\tau{=}0.5$ concentrates weight on a single register per token and favors MMMU, while the flattest at $\tau{=}2.0$ amplifies total modulation to roughly three times the base score, causing differentiable Top-K gradient sparsity and the weakest averages. The moderate settings split by task family, $\tau{=}1.0$ toward OCRBench and TextVQA and $\tau{=}1.5$ toward POPE and AI2D.

\begin{table*}[!t]
\centering
\small
\setlength{\tabcolsep}{6pt}
\renewcommand{\arraystretch}{1.12}
\begin{tabular}{@{}l|cccccccc|c@{}}
\hline
$M$ & POPE & MME & OCR & DocVQA & TextVQA & AI2D & MMMU & SciQA & Avg \\
\hline
\multicolumn{10}{c}{\textit{Budget = 5\%}} \\
0, BL & 72.04 & 1899.2 & 509 & 58.29 & 67.61 & 75.45 & 44.44 & 82.30 & 78.9\% \\
1 & \textbf{76.81} & 2038.9 & 487 & 58.19 & 64.28 & 77.27 & 45.67 & 81.76 & 80.0\% \\
2 & 75.03 & 1981.2 & 522 & 60.19 & 67.69 & \textbf{77.36} & \textbf{46.00} & 82.60 & 80.9\% \\
3 & 76.66 & \textbf{2117.5} & 518 & \textbf{60.45} & 66.42 & 76.33 & 45.56 & 82.20 & 81.4\% \\
4, adopted & 75.70 & 2067.0 & \textbf{535} & 60.14 & \textbf{68.21} & 76.46 & 45.67 & \textbf{82.65} & \textbf{81.5\%} \\
8 & 75.72 & 2034.4 & 505 & 58.37 & 66.76 & 77.04 & 45.44 & 81.46 & 80.3\% \\
\hline
\multicolumn{10}{c}{\textit{Budget = 10\%}} \\
0, BL & 79.56 & 2154.2 & 644 & 77.28 & 75.40 & 84.91 & 46.44 & 83.84 & 89.0\% \\
1 & \textbf{83.10} & 2223.2 & 656 & 76.44 & 72.92 & 85.20 & 45.56 & 83.74 & 89.4\% \\
2 & 81.44 & \textbf{2224.1} & 654 & 77.37 & 73.97 & 84.78 & 46.78 & 84.53 & 89.8\% \\
3 & 82.35 & 2217.0 & 660 & 77.71 & 72.96 & 83.87 & 46.67 & 83.64 & 89.6\% \\
4, adopted & 82.28 & 2220.1 & \textbf{670} & \textbf{78.21} & \textbf{74.74} & 84.52 & 47.33 & \textbf{84.88} & \textbf{90.5\%} \\
8 & 82.29 & 2164.0 & 646 & 76.12 & 73.12 & \textbf{85.62} & \textbf{47.44} & 84.63 & 89.5\% \\
\hline
\multicolumn{10}{c}{\textit{Budget = 20\%}} \\
0, BL & 84.17 & 2290.8 & 774 & 89.74 & 80.00 & 90.09 & 48.89 & 85.52 & 96.3\% \\
1 & 85.49 & \textbf{2313.1} & \textbf{766} & 87.91 & 77.88 & 90.32 & 47.89 & 84.63 & 95.5\% \\
2 & 84.18 & 2287.1 & 760 & \textbf{88.91} & \textbf{78.62} & 90.41 & \textbf{49.00} & 84.88 & \textbf{95.7\%} \\
3 & 85.33 & 2278.6 & 754 & 88.75 & 77.91 & 89.48 & 48.44 & \textbf{85.23} & 95.4\% \\
4, adopted & \textbf{85.71} & 2285.0 & 749 & 88.90 & \textbf{78.62} & 90.00 & \textbf{49.00} & 85.13 & \textbf{95.7\%} \\
8 & 84.83 & 2270.6 & 756 & 88.33 & 77.94 & \textbf{90.54} & \textbf{49.00} & \textbf{85.23} & 95.5\% \\
\hline
\end{tabular}
\caption{Register count ablation on Qwen2.5-VL-7B at $\tau{=}1.0$. Best in bold, excluding the $M{=}0$ baseline.}
\label{tab:reg_count}
\end{table*}

The register count follows an inverted-U. A single register lifts POPE most but sacrifices text-dense benchmarks, since one channel must serve boosting and suppression simultaneously. Four registers give the best cross-budget balance, and eight introduce redundancy: visualization shows several channels collapsing onto near-identical activation patterns. The differences among two, three, and four registers at 5\% are within the seed variation of Appendix~\ref{sec:seeds}.

\begin{table*}[!t]
\centering
\small
\setlength{\tabcolsep}{6pt}
\renewcommand{\arraystretch}{1.12}
\begin{tabular}{@{}l|cccccccc|c@{}}
\hline
Schedule & POPE & MME & OCR & DocVQA & TextVQA & AI2D & MMMU & SciQA & Avg \\
\hline
\multicolumn{10}{c}{\textit{Budget = 5\%}} \\
None, $0{\to}0$ & 71.58 & 2049 & 512 & 58.61 & 67.82 & 75.71 & \textbf{45.67} & 81.21 & 79.9\% \\
Weak, $0.05{\to}1$ & 75.85 & \textbf{2078} & 513 & 58.66 & \textbf{68.18} & 78.21 & \textbf{46.00} & \textbf{82.80} & 81.4\% \\
Std, $0.1{\to}2$, adopted & \textbf{76.33} & 2058 & \textbf{514} & \textbf{61.25} & 68.08 & \textbf{78.43} & 45.11 & 82.05 & \textbf{81.4\%} \\
Strong, $0.2{\to}3$ & 75.05 & 1989 & 504 & 58.40 & 66.65 & 75.32 & 44.67 & 81.51 & 79.5\% \\
\hline
\multicolumn{10}{c}{\textit{Budget = 10\%}} \\
None, $0{\to}0$ & 79.28 & 2170 & 650 & 76.83 & 72.88 & 84.00 & 45.89 & 83.49 & 88.4\% \\
Weak, $0.05{\to}1$ & 82.10 & \textbf{2232} & 661 & 76.61 & 73.81 & 85.65 & \textbf{47.56} & 84.13 & 90.2\% \\
Std, $0.1{\to}2$, adopted & \textbf{82.95} & 2201 & \textbf{663} & \textbf{79.03} & \textbf{74.03} & \textbf{86.59} & 47.33 & \textbf{84.28} & \textbf{90.6\%} \\
Strong, $0.2{\to}3$ & 81.03 & 2175 & 653 & 76.57 & 73.28 & 84.23 & 46.78 & 83.49 & 89.0\% \\
\hline
\multicolumn{10}{c}{\textit{Budget = 20\%}} \\
None, $0{\to}0$ & 83.63 & 2267 & 762 & 88.33 & 76.78 & 89.48 & 48.11 & 85.03 & 94.9\% \\
Weak, $0.05{\to}1$ & 85.38 & \textbf{2305} & 751 & 88.11 & \textbf{78.49} & 90.32 & 47.67 & 85.32 & 95.4\% \\
Std, $0.1{\to}2$, adopted & \textbf{85.71} & 2266 & \textbf{770} & \textbf{88.81} & 78.32 & \textbf{90.93} & \textbf{49.44} & 85.28 & \textbf{96.1\%} \\
Strong, $0.2{\to}3$ & 84.80 & 2296 & 750 & 88.16 & 78.22 & 89.77 & 49.22 & \textbf{85.37} & 95.6\% \\
\hline
\end{tabular}
\caption{Constraint loss ablation on Qwen2.5-VL-7B. Best in bold.}
\label{tab:supp_constraint}
\end{table*}

Removing the constraint entirely collapses POPE by 4.75 points at 5\% while barely affecting OCRBench, showing that the soft-to-hard mask gap disproportionately harms perception benchmarks whose boundary tokens carry the most weight. The strongest schedule is worse than none at 5\%: its gradients dominate the cross-entropy early in training, so the scorer minimizes mask disagreement instead of task performance. The ordering none, weak, standard, strong forms the same inverted-U as the register count.

\FloatBarrier
\section{Efficiency Details}

Table~\ref{tab:efficiency} reports the full memory, prefill, and end-to-end latency measurements behind the efficiency paragraph of the main text. Memory is the peak allocated GPU memory. FastV incurs the largest memory because it runs the first LLM layer on all tokens before pruning.

Our scorer runs one forward pass after the vision encoder followed by a single top-$k$ selection, so its own cost is flat in the budget. It delivers the fastest prefill and the lowest end-to-end latency at every budget, and its memory sits at most 0.03\,GiB above DivPrune, the footprint of the 13.8M scorer parameters. DivPrune is competitive at 5\% but its iterative max-min selection scales with the number of kept tokens, falling back to DART's level at 20\%, 208.3 against 207.4\,ms. Speedups narrow from 2.23 to 1.86 times as the budget widens, because the LLM prefill over the kept tokens again dominates the runtime. Decoding, measured as latency minus prefill, shrinks less: from 123.5\,ms to between 102.6 and 108.6\,ms at 5\%, so prefill accounts for most of the latency reduction and of the differences between methods.

The scorer itself costs about 0.07 TFLOPs per image at 1{,}952 visual tokens: 50.3 GFLOPs for the query and key projections, 13.7 for the attention logits, and 3.6 for the gating MLP. Timed in isolation on 100 DocVQA images at the processor's default resolution, where they average 4{,}932 visual tokens, it takes 2.1\,ms per image, 0.39 to 0.46\% of their prefill time across budgets.

\begin{table*}[!t]
\centering
\small
\setlength{\tabcolsep}{3.5pt}
\renewcommand{\arraystretch}{1.15}
\begin{tabular}{l l cccc}
\toprule
Budget & Method & Mem (GiB) $\downarrow$ & Prefill (ms) $\downarrow$ & Speedup $\uparrow$ & Latency (ms) $\downarrow$ \\
\midrule
100\% & Baseline & 17.31 & 353.1 & 1.00$\times$ & 476.6 \\
\midrule
\multirow{4}{*}{5\%}
 & FastV & 16.68 & 177.9 & 1.98$\times$ & 280.5 \\
 & DART & 15.89 & 180.2 & 1.96$\times$ & 288.8 \\
 & DivPrune & \textbf{15.75} & \underline{163.5} & \underline{2.16$\times$} & \underline{267.1} \\
 & \textbf{Ours} & \underline{15.78} & \textbf{158.0} & \textbf{2.23$\times$} & \textbf{263.1} \\
\midrule
\multirow{4}{*}{10\%}
 & FastV & 16.68 & 183.9 & 1.92$\times$ & 287.2 \\
 & DART & 15.89 & 185.1 & 1.91$\times$ & \underline{284.5} \\
 & DivPrune & \textbf{15.75} & \underline{173.2} & \underline{2.04$\times$} & 284.6 \\
 & \textbf{Ours} & \underline{15.78} & \textbf{165.7} & \textbf{2.13$\times$} & \textbf{276.5} \\
\midrule
\multirow{4}{*}{20\%}
 & FastV & 16.68 & \underline{206.9} & \underline{1.71$\times$} & 314.4 \\
 & DART & \textbf{15.90} & 207.4 & 1.70$\times$ & \underline{312.3} \\
 & DivPrune & \textbf{15.90} & 208.3 & 1.70$\times$ & 331.3 \\
 & \textbf{Ours} & \underline{15.92} & \textbf{189.9} & \textbf{1.86$\times$} & \textbf{301.0} \\
\bottomrule
\end{tabular}
\caption{Inference efficiency on Qwen2.5-VL-7B, measured on DocVQA with two RTX 4090 GPUs and 1{,}952 average visual tokens. Latency is the end-to-end generation time per sample.}
\label{tab:efficiency}
\end{table*}

\begin{table*}[!t]
\centering
\small
\setlength{\tabcolsep}{6pt}
\renewcommand{\arraystretch}{1.15}
\begin{tabular}{@{}l|cccccccc|c@{}}
\hline
Method & POPE & MME & OCR & DocVQA & TextVQA & AI2D & MMMU & SciQA & Avg \\
\hline
Uncompressed & 88.44 & 2269.1 & 823 & 97.83 & 79.61 & 94.01 & 56.44 & 98.46 & 100\% \\
\hline
\multicolumn{10}{c}{\textit{Budget = 5\%}} \\
DART & 60.59 & 1721.9 & 246 & 28.67 & 50.21 & 70.60 & 50.44 & 83.84 & 64.5\% \\
DivPrune & \textbf{76.15} & 1778.3 & 310 & 38.46 & 57.46 & 70.89 & 51.00 & 84.78 & 70.7\% \\
VisionSelector & 60.20 & 1628.0 & 350 & 46.09 & 61.41 & 76.68 & 50.44 & 82.80 & 70.2\% \\
\textbf{Ours} & 66.76 & \textbf{1794.2} & \textbf{353} & \textbf{49.00} & \textbf{61.51} & \textbf{77.98} & \textbf{51.22} & \textbf{87.61} & \textbf{73.4\%} \\
\hline
\multicolumn{10}{c}{\textit{Budget = 10\%}} \\
DART & 75.22 & 1983.1 & 403 & 49.36 & 62.72 & 73.32 & 52.33 & 89.89 & 76.6\% \\
DivPrune & \textbf{84.27} & 1922.4 & 414 & 56.19 & 65.62 & 77.20 & 51.67 & 88.40 & 79.2\% \\
VisionSelector & 72.64 & 1882.0 & \textbf{522} & \textbf{72.53} & 69.26 & 82.38 & 52.78 & 87.06 & 82.4\% \\
\textbf{Ours} & 77.51 & \textbf{2041.9} & 509 & 72.52 & \textbf{69.99} & \textbf{83.23} & \textbf{53.11} & \textbf{91.52} & \textbf{84.6\%} \\
\hline
\multicolumn{10}{c}{\textit{Budget = 20\%}} \\
DART & 85.55 & 2133.7 & 581 & 76.62 & 72.70 & 79.24 & 54.33 & \textbf{95.19} & 88.5\% \\
DivPrune & \textbf{87.49} & 2011.7 & --- & 75.78 & 73.05 & 84.07 & 52.89 & 93.01 & --- \\
VisionSelector & 77.23 & 2087.4 & \textbf{679} & \textbf{90.11} & \textbf{75.30} & \textbf{88.83} & 54.11 & 93.36 & 91.7\% \\
\textbf{Ours} & 83.96 & \textbf{2198.1} & 667 & 88.46 & 75.21 & 88.34 & \textbf{55.22} & 94.55 & \textbf{93.2\%} \\
\hline
\end{tabular}
\caption{Full comparison on LLaVA-OneVision-1.5-8B across three budgets. Best in bold. Dashes mark the out-of-memory entry and the average it prevents.}
\label{tab:llava_full}
\end{table*}

\section{Full LLaVA-OneVision-1.5-8B Results}

Table~\ref{tab:llava_full} reports the full cross-architecture comparison behind the LLaVA-OneVision-1.5-8B paragraph of the main text. Two patterns stand out. First, the gains mirror those on Qwen2.5-VL: the average-retention margin over VisionSelector is 3.2 points at 5\%, 2.2 at 10\%, and narrows to 1.5 at 20\%, where the two learnable scorers split the individual benchmarks. The gain concentrates in the aggressive regime on both architectures. Second, DivPrune holds the best POPE at every budget yet collapses on the information-dense benchmarks, reaching 56.19 on DocVQA at 10\% against our 72.52. POPE asks binary object-presence questions and rewards broad coverage, the comfort zone of a diversity criterion; document understanding instead requires concentrating the budget on text regions, which uniform coverage dilutes. These results come from single training runs.

\section{Cross-Scale Results on Qwen2.5-VL-3B}

Table~\ref{tab:supp_3b} reports the comparison on Qwen2.5-VL-3B under the evaluation protocol of the main experiments. The 3B scorer uses $\tau{=}1.0$, a 128-unit gating MLP, and a global batch of 64 on one GPU; all other settings follow the 7B model. Three observations complement the main results. First, the gap between learnable and training-free scorers widens at the smaller scale: at a 5\% budget the best training-free method reaches 69.2\% average retention against our 79.6\%. Second, TextVQA shows the largest single gain, 7.50 points over the strongest alternative scorer at 5\%. Third, the 20\% regression observed on the 7B model does not appear at 3B: our scorer stays ahead on average retention at every budget, by 0.4 points at 20\%. These results come from single training runs.

\begin{table*}[!t]
\centering
\small
\setlength{\tabcolsep}{6pt}
\renewcommand{\arraystretch}{1.12}
\begin{tabular}{@{}l|cccccccc|c@{}}
\hline
Method & POPE & MME & OCR & DocVQA & TextVQA & AI2D & MMMU & SciQA & Avg \\
\hline
Uncompressed & 87.12 & 2157.2 & 790 & 92.81 & 77.85 & 90.74 & 46.67 & 80.12 & 100\% \\
\hline
\multicolumn{10}{c}{\textit{Budget = 5\%}} \\
FastV & 52.30 & 1571.7 & 269 & 38.16 & 54.61 & 70.66 & 43.89 & 78.28 & 68.5\% \\
PruMerge+ & 69.97 & 1500.1 & 190 & --- & 36.27 & 65.48 & --- & 78.19 & --- \\
VisionZip & \textbf{75.54} & 1552.6 & 234 & 20.74 & 26.63 & 64.22 & --- & 76.20 & --- \\
DART & 65.95 & 1616.6 & 209 & 20.66 & 32.25 & 63.76 & \underline{44.56} & 76.80 & 62.8\% \\
DivPrune & 71.61 & 1655.9 & 278 & 32.28 & 47.53 & 66.19 & 44.11 & 76.75 & 69.2\% \\
VisionSelector & \underline{72.74} & \underline{1678.5} & \underline{429} & \underline{48.88} & \underline{58.01} & \underline{71.79} & 44.33 & \underline{79.42} & \underline{77.0\%} \\
\textbf{Ours} & 72.06 & \textbf{1762.7} & \textbf{449} & \textbf{50.64} & \textbf{65.51} & \textbf{73.74} & \textbf{44.78} & \textbf{79.77} & \textbf{79.6\%} \\
\hline
\multicolumn{10}{c}{\textit{Budget = 10\%}} \\
FastV & 70.57 & 1835.9 & 414 & 54.39 & 65.40 & 76.78 & \underline{45.44} & 79.18 & 80.2\% \\
PruMerge+ & 77.63 & 1757.3 & 350 & --- & 46.61 & 68.56 & --- & 78.88 & --- \\
VisionZip & 78.50 & 1675.1 & 326 & 41.86 & 43.51 & 69.43 & --- & 79.33 & --- \\
DART & 75.15 & 1743.9 & 306 & 32.22 & 44.92 & 65.28 & \underline{45.44} & \underline{80.12} & 70.9\% \\
DivPrune & \underline{80.76} & 1815.8 & 405 & 46.18 & 56.91 & 69.17 & 44.78 & 78.43 & 77.6\% \\
VisionSelector & 79.96 & \underline{1947.7} & \underline{592} & \underline{68.28} & \underline{69.87} & \underline{81.28} & 44.44 & 79.92 & \underline{88.1\%} \\
\textbf{Ours} & \textbf{81.30} & \textbf{1990.6} & \textbf{595} & \textbf{70.70} & \textbf{72.55} & \textbf{81.57} & \textbf{46.00} & \textbf{80.17} & \textbf{89.9\%} \\
\hline
\multicolumn{10}{c}{\textit{Budget = 20\%}} \\
FastV & 79.77 & 1995.4 & 563 & 72.96 & 71.21 & 83.32 & 44.67 & 78.98 & 88.9\% \\
PruMerge+ & 83.11 & 1985.5 & 479 & --- & 58.60 & 74.26 & --- & 79.67 & --- \\
VisionZip & 84.17 & 1897.9 & 512 & 69.23 & 60.23 & 79.18 & --- & 79.82 & --- \\
DART & 82.37 & 1894.9 & 430 & 51.41 & 56.22 & 68.85 & \underline{45.78} & \textbf{80.91} & 79.9\% \\
DivPrune & \textbf{85.37} & 1934.5 & 533 & 63.02 & 66.27 & 77.46 & 44.56 & 80.17 & 86.1\% \\
VisionSelector & 84.48 & \underline{2038.3} & \underline{709} & \underline{84.20} & \underline{74.97} & \underline{86.69} & \textbf{46.22} & 79.67 & \underline{95.3\%} \\
\textbf{Ours} & \underline{85.03} & \textbf{2071.0} & \textbf{713} & \textbf{85.07} & \textbf{75.77} & \textbf{87.01} & 45.33 & \underline{80.22} & \textbf{95.7\%} \\
\hline
\end{tabular}
\caption{Comparison on Qwen2.5-VL-3B across three budgets. Best in bold, second best underlined, excluding the uncompressed row. Dashes mark out-of-memory or unavailable entries. VisionSelector and ours are learnable; the rest are training-free.}
\label{tab:supp_3b}
\end{table*}

\section{Score-Concentration Adaptive Budget Details}

The main text compares the adaptive budget against a fixed budget re-evaluated at the realized per-benchmark average, which Table~\ref{tab:supp_adaptive_direct} details. Under this control the largest gains are on the information-dense benchmarks, MME by 7.2 points and OCRBench by 6, where score concentration varies most across images and a uniform budget misallocates tokens. POPE and ScienceQA change negligibly, consistent with their narrow entropy distributions, and MMMU is the only notable regression at 0.6 points. Realized average budgets range from 6.7\% on MME to 8.5\% on DocVQA, about 57 of 858 visual tokens on MME and 166 of 1{,}952 on DocVQA. Appendix~\ref{sec:selection} shows that the normalized entropy tracks score concentration rather than image complexity. Table~\ref{tab:supp_adaptive_interp} lists the fixed endpoints for reference.

\begin{table}[!htb]
\centering
\small
\setlength{\tabcolsep}{4pt}
\renewcommand{\arraystretch}{1.12}
\begin{tabular}{@{}lcccc@{}}
\toprule
Benchmark & Avg $b$ & Adaptive & Fixed@$b$ & $\Delta$ \\
\midrule
POPE & 7.0\% & 79.86 & 79.93 & $-$0.07 \\
MME & 6.7\% & 2133.7 & 2126.5 & $+$7.2 \\
OCRBench & 8.0\% & 615 & 609 & $+$6 \\
DocVQA & 8.5\% & 75.89 & 75.51 & $+$0.38 \\
TextVQA & 6.9\% & 71.11 & 70.98 & $+$0.13 \\
AI2D & 7.9\% & 84.88 & 84.07 & $+$0.81 \\
MMMU & 7.7\% & 47.11 & 47.67 & $-$0.56 \\
ScienceQA & 7.3\% & 83.44 & 83.49 & $-$0.05 \\
\bottomrule
\end{tabular}
\caption{Adaptive budget against a fixed budget re-evaluated at the realized average on Qwen2.5-VL-7B. $\Delta$ is adaptive minus fixed at the same average cost.}
\label{tab:supp_adaptive_direct}
\end{table}

\begin{table}[!htb]
\centering
\small
\setlength{\tabcolsep}{4pt}
\renewcommand{\arraystretch}{1.12}
\begin{tabular}{@{}lcccc@{}}
\toprule
Benchmark & Fixed@5\% & Fixed@10\% & Adaptive & Avg $b$ \\
\midrule
POPE & 76.33 & 82.95 & 79.86 & 7.0\% \\
MME & 2057.9 & 2200.6 & 2133.7 & 6.7\% \\
OCRBench & 514 & 663 & 615 & 8.0\% \\
DocVQA & 61.25 & 79.03 & 75.89 & 8.5\% \\
TextVQA & 68.08 & 74.03 & 71.11 & 6.9\% \\
AI2D & 78.43 & 86.59 & 84.88 & 7.9\% \\
MMMU & 45.11 & 47.33 & 47.11 & 7.7\% \\
ScienceQA & 82.05 & 84.28 & 83.44 & 7.3\% \\
\bottomrule
\end{tabular}
\caption{Adaptive budget with the fixed 5\% and 10\% endpoints for reference on Qwen2.5-VL-7B.}
\label{tab:supp_adaptive_interp}
\end{table}

\section{Video Benchmark Details}

Table~\ref{tab:mvbench} gives the full MVBench comparison behind the video paragraph of the main text. The scorer is applied to sampled video frames without any video-specific training, yet stays within 0.7 points of the best accuracy at both budgets. PruneSiD holds that best accuracy but pays for it in speed: its prefill is 19\% slower than ours at 5\%, 643.9 against 540.5\,ms. On the image benchmarks of the main comparison PruneSiD also trails our scorer at every budget, reaching 63.0\% average retention against our 81.4\% at 5\%. Video inputs magnify the value of compression. The uncompressed prefill of 1413.3\,ms is four times the single-image cost, and our 2.61 times speedup at 5\% accordingly exceeds the image-side 2.23.

\begin{table}[!htb]
\centering
\small
\setlength{\tabcolsep}{3pt}
\resizebox{0.98\columnwidth}{!}{%
\begin{tabular}{l cc cc cc}
\toprule
 & \multicolumn{2}{c}{Accuracy} & \multicolumn{2}{c}{Prefill (ms)} & \multicolumn{2}{c}{Speedup} \\
\cmidrule(lr){2-3} \cmidrule(lr){4-5} \cmidrule(lr){6-7}
Method & 5\% & 10\% & 5\% & 10\% & 5\% & 10\% \\
\midrule
Uncompressed & \multicolumn{2}{c}{68.10} & \multicolumn{2}{c}{1413.3} & \multicolumn{2}{c}{1.00$\times$} \\
\midrule
DART & 56.52 & 60.88 & 612.7 & 655.0 & 2.31$\times$ & 2.16$\times$ \\
DivPrune & \underline{61.33} & 63.92 & \underline{552.3} & \underline{614.2} & \underline{2.56$\times$} & \underline{2.30$\times$} \\
PruneSiD & \textbf{61.98} & \textbf{64.67} & 643.9 & 700.7 & 2.19$\times$ & 2.02$\times$ \\
\textbf{Ours} & 61.30 & \underline{64.05} & \textbf{540.5} & \textbf{576.7} & \textbf{2.61$\times$} & \textbf{2.45$\times$} \\
\bottomrule
\end{tabular}
}
\caption{MVBench accuracy and prefill latency on Qwen2.5-VL-7B. The scorer is trained on image data only.}
\label{tab:mvbench}
\end{table}

\section{Reproducibility Checklist}

This section collects details referenced by the reproducibility checklist. \textbf{Hyperparameters.} Method-specific hyperparameters were selected by the sweeps reported in this appendix: the register count over $M \in \{1,2,3,4,8\}$, the temperature over $\tau \in \{0.5, 1.0, 1.5, 2.0\}$, the combination and normalization over the full two-by-two grid, the gating design against score-aware, margin-based, and shared alternatives, and the constraint-loss schedule against weaker, stronger, and no-constraint alternatives. Optimizer hyperparameters follow the configuration of prior work without further search. \textbf{Number of runs.} The main tables report one training run per configuration, evaluated once with greedy decoding. The seed study of Appendix~\ref{sec:seeds} trains the no-anchor scorer, the $\lambda$-only control, frozen registers, and our scorer with two further seeds; every other variant is a single run. \textbf{Statistical information.} The seed study reports means, standard deviations, and paired differences with standard errors over three seeds. The foreground-precision comparison carries bootstrap 95\% confidence intervals over the 500 COCO images: at the 5\% budget, 53.1 [51.0, 55.1] for our method against 45.6 [43.5, 47.6] for the no-anchor scorer, so the intervals do not overlap, and Table~\ref{tab:fg_seeds} repeats the comparison on seed-paired retrains. Benchmark tables report single-run scores, following common practice for frozen-backbone evaluation.

\end{document}